%% file: main.tex
\documentclass{article}
\usepackage{watchweave_preprint,times}
\usepackage[T1]{fontenc}
\usepackage[utf8]{inputenc}
\usepackage{amsmath,amssymb,booktabs,tabularx,multirow}
\usepackage{graphicx,xcolor,microtype}
\usepackage{colortbl}
\definecolor{oursrow}{HTML}{EAF3FC}
\definecolor{baselinegray}{gray}{0.42}
\usepackage{needspace}
\usepackage{placeins}
\usepackage{algorithm}
\usepackage{algpseudocode}
\usepackage{hyperref,url}
\DeclareRobustCommand{\wwrevision}[1]{#1}
\ifdefined\pdfminorversion\pdfminorversion=7\fi
\ifdefined\XeTeXversion\fi
\hypersetup{
  hidelinks,
  pdftitle={WatchWeave: Concurrent Proactive Perception and Transactional Action over Streaming Video}}
\newcommand{\method}{WatchWeave}
\newcommand{\state}[1]{\texttt{#1}}

\title{WatchWeave: Concurrent Proactive\\
Perception and Transactional Action\\
over Streaming Video}
\input{authors}
\iclrfinalcopy
\renewcommand{\headrulewidth}{0pt}
\date{}
\begin{document}
\maketitle
\begin{abstract}
Streaming video assistants must sustain user requests across ongoing
observations, intervening questions, and instruction changes.
Timely responses require tracking both visual events and the changing
requests and reminder histories associated with them.
We introduce \method{}, a runtime for concurrent proactive perception
over a shared video stream. It maintains independently editable,
versioned per-request records (Watches) and combines event-phase and
transition evidence with reminder history to determine notification
eligibility for each request.
It checks proposed updates against current state and revalidates requests
before releasing generated responses.
On all 3,738 IPIBench episodes, \method{} achieves Overall scores of
30.58\% and 34.54\% with Qwen3-VL-8B and Qwen3-VL-32B, respectively.
The 8B configuration exceeds published same-backbone IPI-Agent by
2.93 percentage points, with gains in repeated monitoring and multi-task
management. On all 250 OmniInteract samples, native speech achieves
an overall Interaction-Aware Quality-Timeliness F1 (IA-QTF1) score of
0.420 under video-time evaluation, extending
the assessment to continuous multimodal interaction.
\end{abstract}
\begin{figure}[H]
  \centering
  \includegraphics[width=0.94\linewidth]{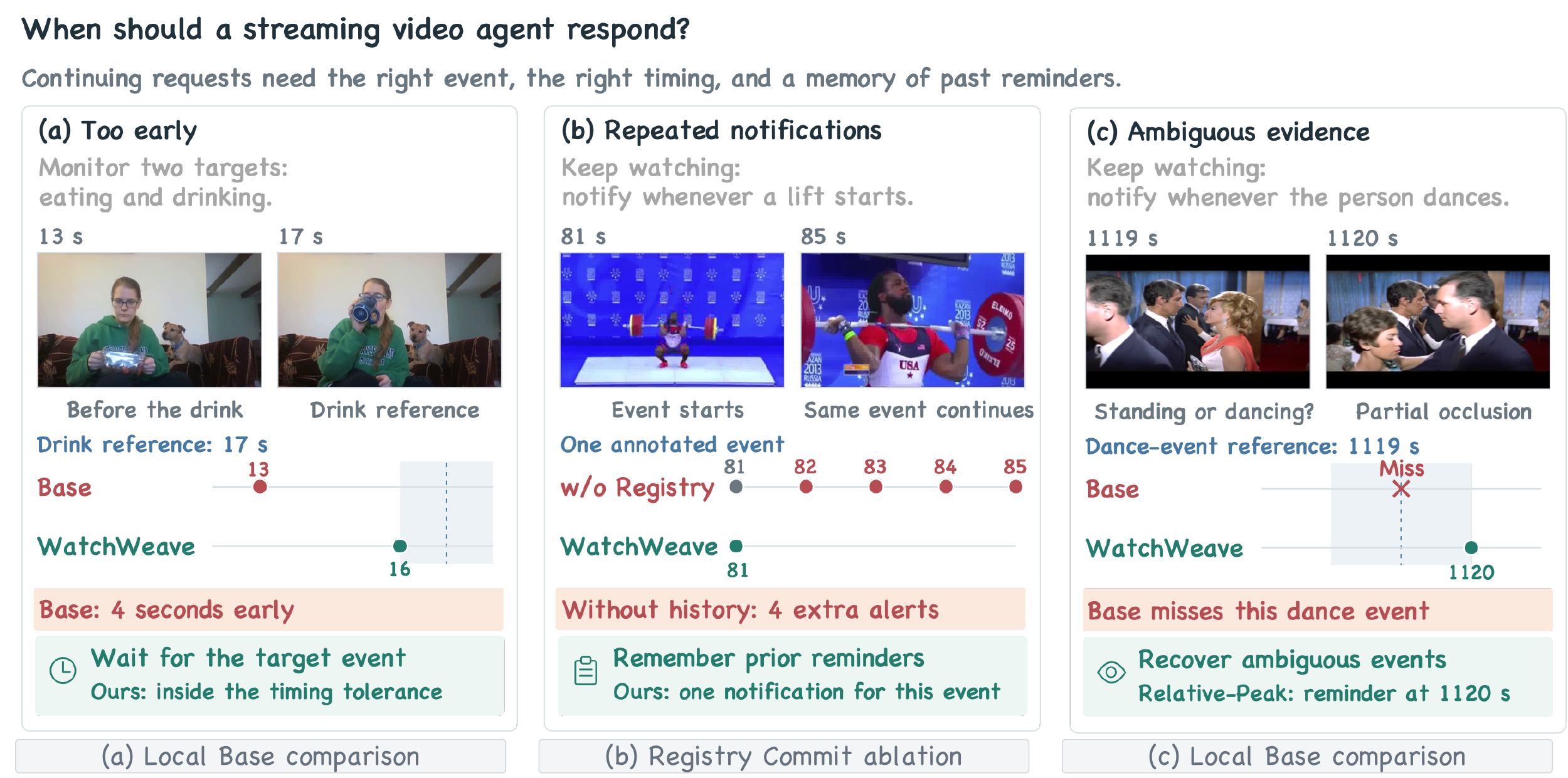}
  \caption{\textbf{Premature, repeated, and missed notifications in streaming video.}
  Selected 8B IPIBench traces compare \method{} with a local reference baseline
  in (a,c) and its Registry Commit ablation in (b).}
  \label{fig:intro}
\end{figure}
\section{Introduction}
\label{sec:introduction}
Video-language interaction is moving from completed clips to unfolding
streams \citep{videollmonline,mmduet,dispider}, where delegated monitoring
requires deciding when to respond \citep{proactivevideoqa,streamready}.
Instructions must persist until fulfilled, revised, or cancelled, even
across intervening questions \citep{ipibench}. We consider multiple requests
sharing one stream: ``notify me when this person eats, and separately when
they drink'' establishes two independently completed or edited targets.

Three sources of change complicate monitoring. Intervening questions and
edits require retaining unfinished targets; IPIBench reports weakened
monitoring after such questions \citep{ipibench}. Fluctuating visual evidence
can obscure event boundaries: a cup approaching the mouth resembles
drinking, and brief actions may be only partly observed. Isolated
predictions can produce premature, duplicate, or missed reminders
(Figure~\ref{fig:intro}). Finally, requests or reminder histories may change
during inference: cancellation can invalidate an otherwise correct answer
before it is ready. Valid notification thus depends on event evidence,
request requirements, prior notifications, and execution-time state.

IPI-Agent addresses task retention through structured proactive memory
and supports additions, edits, cancellation, and parallel monitoring.
Its temporal gate suppresses or recovers responses using thresholded
changes in task--video similarity \citep[Secs.~4.2--4.3]{ipibench}.
Such changes measure visual support, but do not by themselves determine
whether an occurrence has already been reported or a request has changed
since inference began. We study this as \emph{concurrent proactive perception}:
maintaining multiple simultaneously active, independently editable requests
over a shared stream and deciding when each warrants a valid response.

\begin{figure}[t]
  \centering
  \includegraphics[width=0.92\linewidth]{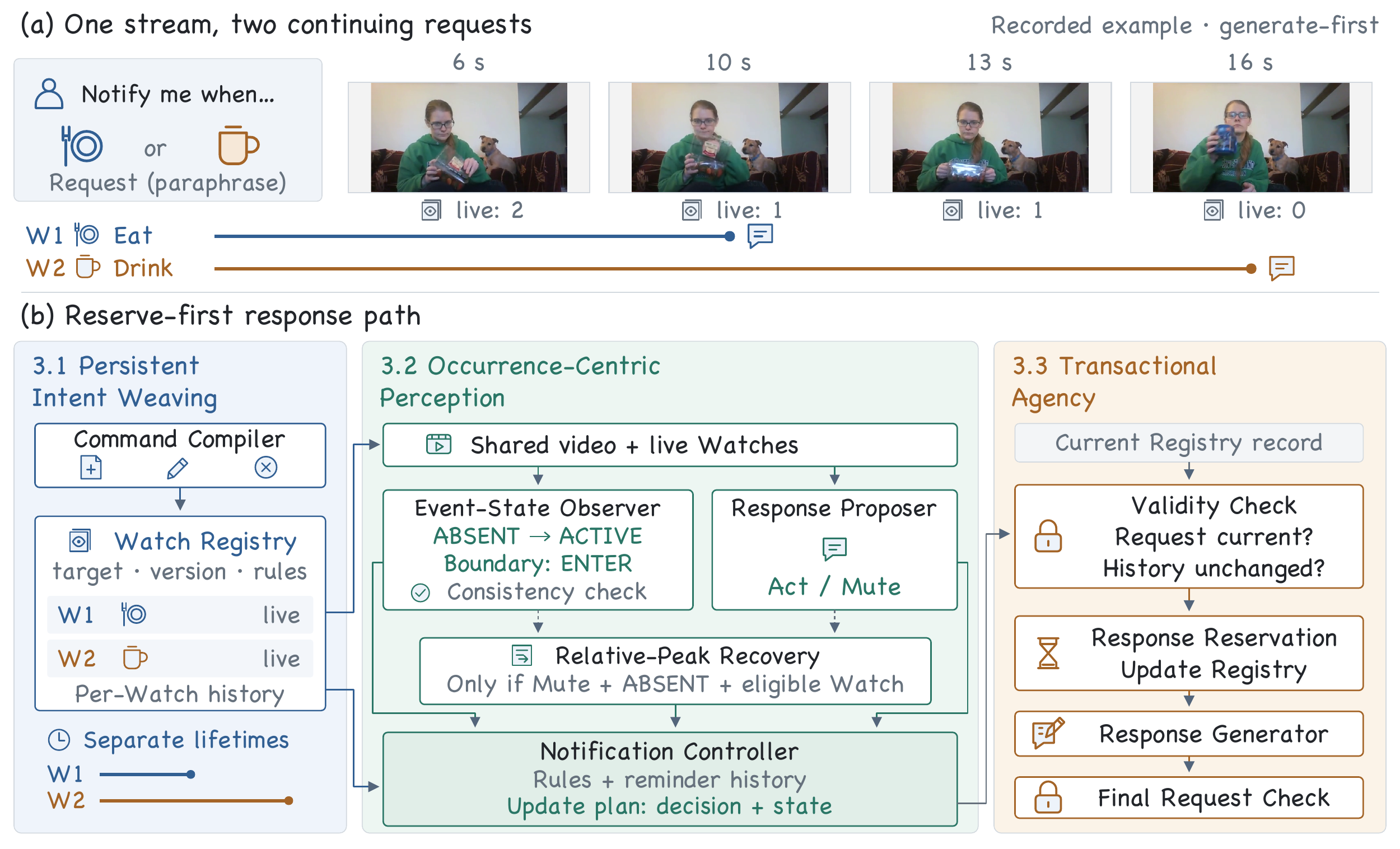}
  \caption{\textbf{From continuing requests to valid responses.}
  (a) IPIBench Multi-task Management~10 with Qwen3-VL-32B:
  eating/drinking Watches complete independently at 10/16\,s via the
  generate-first path. (b) Reserve-first architecture
  (Sections~\ref{sec:intent}--\ref{sec:authority}): evidence and reminder
  history determine a plan, which is checked against current Registry state
  before reservation, generation, and final request validation.
  Solid arrows carry evidence/plans; dashed arrows mark conditional recovery.}
  \label{fig:framework}
\end{figure}

\method{} binds perceptual evidence, notification history, and execution
to the same versioned request through three mechanisms
(Figure~\ref{fig:framework}).
\textbf{Persistent Intent Weaving} maintains each target as a versioned
\emph{Watch} with its own instructions and history.
\textbf{Occurrence-Centric Perception} separates event progress from reminder
eligibility, combining evidence and request history to handle new and repeated
notifications. An optional Relative-Peak branch proposes supplementary
candidates when the ordinary paths remain silent.
\textbf{Transactional Agency} checks proposed updates against current state
and revalidates requests before releasing generated responses.

On all 3,738 IPIBench episodes, \method{} obtains Overall scores of
30.58\% and 34.54\% with Qwen3-VL-8B and Qwen3-VL-32B, respectively.
Against published same-backbone IPI-Agent, 8B improves
Overall by 2.93 percentage points, Repeated Proactiveness by 5.66,
and Multi-task Management by 5.20, supporting sustained monitoring
and concurrent request handling. Component removals examine the roles
of event tracking, persistence, and recovery. Under video-time evaluation
on all 250 OmniInteract samples, native speech reaches IA-QTF1 scores of
0.420 overall and 0.165 on continuous-response 1QnA.

\suppressfloats[t]
\section{Related Work}
\label{sec:related}
\paragraph{Streaming video perception and response timing.}
Video representation methods improve the evidence available for understanding
\citep{pan2026ufvideo,yuan2025date}, while streaming architectures
support online processing \citep{videollmonline,videollmmod,flashvstream,videochatonline,rekv,pan2026streamweave,streamingvlm,yuan2026unicomp}.
Proactive models further address response
timing and anticipation \citep{lionfs,dispider,streambridge,mmduet,mmduet2,streamo,streamagent,streamready,responseg1}.
Our focus is whether this evidence still warrants a notification under the
request's current state and reminder history.

\paragraph{Persistent requests and valid execution.}
Visual feedback and egocentric assistants connect observations to user needs
\citep{vispeak,egospeak,proassist}. IPI-Agent uses persistent memory and
similarity-change gating \citep{ipibench}; ProAct and ProEvent organize
actions through task graphs and mutable timetables, respectively
\citep{proact,proevent}. Complementary work studies concurrent-state
consistency and pre-commit intent validation \citep{herlihy1990,vigil}.
WatchWeave integrates visual event tracking, per-request reminder history,
and execution-time validation in one streaming runtime.
This connects the perception question of what happened with the interaction
question of which outstanding request should receive a response.

\Needspace{8\baselineskip}
\paragraph{Evaluation and multimodal interaction.}
Benchmarks assess temporal and streaming video understanding
\citep{temporalbench,streamingbench,ovobench,rtvbench,svbench,streambench,proactivevideoqa}
and mobile/multimodal interaction \citep{phostream,omnimmi}.
IPIBench and OmniInteract emphasize task management and continuing
interaction, respectively, matching our focus on outstanding user requests.
Always-on models \citep{moshi,aura,qwen3omni,minicpmo} and full-duplex
benchmarks \citep{fdb1,fdb2,fdb} address spoken interaction.
\section{WatchWeave}
\label{sec:method}
\label{sec:problem}
\paragraph{Problem formulation.}
At observation step $t$, the system receives the video and interaction
context $X_t$ available so far. Given evolving user requests and their
notification histories, it must decide when and how to respond while
retaining unfinished tasks across questions and edits.
A request specifies what to detect, when to notify, and what response to
provide. Several requests may refer to the same scene but have different
completion times and reminder rules. The system therefore tracks progress
per request: answering an immediate question leaves ongoing monitoring
intact, while completing one target leaves the others active.
\method{} represents each request as a \emph{Watch} and proceeds in three stages
(Figure~\ref{fig:framework}(b)): maintain the requests, combine visual
evidence with reminder history, and execute the resulting response plans.

\subsection{Persistent Intent Weaving}
\label{sec:intent}
An immediate question should not replace an unfinished monitoring task,
and editing one target should not reset another's history.
The \emph{Command Compiler} therefore separates a compound request into
independently maintained \emph{Watches}. Figure~\ref{fig:framework}(a)
creates one for eating and one for drinking. Watch $i$ at revision $r$ is
\begin{equation}
 W_i^r=(p_i,q_i,a_i),
 \label{eq:watch}
\end{equation}
where $p_i$ describes what to detect, $q_i$ specifies when and how often
to notify, and $a_i$ describes the requested response.
The rules $q_i$ distinguish action onset, state entry, and condition
presence, and specify once-only or repeated reminders with confirmation
and timing requirements.
For example, ``tell me when drinking starts'' asks for an action onset,
whereas ``keep reminding me while the pan is smoking'' calls for repeated
guidance during a continuing condition. Separating the visual target from
the reminder rule lets the same event evidence serve these different requests.

The \emph{Watch Registry} $\mathcal{R}$ stores $W_i^r$ and state $z_{i,t}$:
event evidence, confirmation counts, reminder allocations, and monitoring
status. Instruction edits advance $r$; observations and reminders update
$z_{i,t}$. Adding, editing, or cancelling a target updates its record;
immediate questions leave monitored tasks intact. Watches share video
context but retain independent histories (Figure~\ref{fig:framework}(a)).
Appendix~\ref{app:interfaces} maps this representation to the implementation.

\subsection{Occurrence-Centric Perception}
\label{sec:occurrence}
A drinking event may continue after its reminder. Deciding whether to
notify again therefore requires both visual evidence and reminder history.
Figure~\ref{fig:framework}(b) combines three evidence sources for this decision.

\paragraph{Event evidence and response proposals.}
The \emph{Event-State Observer} supplies $e_{i,t}$: event phases for individual
observations and \emph{boundary labels} for adjacent pairs.
A phase describes what is happening; a boundary describes whether the
target started, stopped, or continued (Table~\ref{tab:pairagreement}).
\begin{table}[t]
\centering\small
\caption{\textbf{Two kinds of event evidence.}
(a) A phase describes one observation. (b) A boundary describes a change
between two observations. The observer predicts both; the runtime checks
their agreement. Non-active means ABSENT, PREPARE, or POST; UNKNOWN is
unresolved.}
\label{tab:pairagreement}
\begin{tabularx}{\linewidth}{@{}lX@{}}
\toprule
\multicolumn{2}{@{}l}{\textbf{(a) Event phases: what is happening now?}}\\
\midrule
ABSENT & Target is inactive, with no preparation or completion cues.\\
PREPARE & Preparation for the target action, before it starts.\\
ACTIVE & Target action, state, or condition currently holds.\\
POST & Action has ended, with visible completion or aftermath.\\
UNKNOWN & Evidence is insufficient to assign a phase.\\
\bottomrule
\end{tabularx}
\par\smallskip
\begin{tabularx}{\linewidth}{@{}llX@{}}
\toprule
\multicolumn{3}{@{}l}{\textbf{(b) Boundary labels: what changed between observations?}}\\
\midrule
Label & Consistent phase pair & Meaning\\
\midrule
ENTER & Non-active $\to$ ACTIVE & Target becomes active.\\
EXIT & ACTIVE $\to$ non-active & Target stops being active.\\
STAY\_ACTIVE & ACTIVE $\to$ ACTIVE & Target remains active.\\
STAY\_INACTIVE & Non-active $\to$ non-active & Neither observation is active.\\
UNKNOWN & Unresolved & Change cannot be determined.\\
\bottomrule
\end{tabularx}
\end{table}

\label{sec:state_boundary_agreement}
Uninterrupted drinking labelled ACTIVE$\to$PREPARE$\to$ACTIVE could
produce a spurious onset. The observer therefore also judges boundaries
directly from paired views. Entry requires agreement: a known non-active
phase followed by ACTIVE must coincide with ENTER. ACTIVE indicates
presence; STAY\_ACTIVE, continuation. Conflicts remain unconfirmed, and
UNKNOWN marks insufficient visual evidence.
Observation identities prevent duplicate entries across overlapping windows
(Appendix~\ref{sec:evidence_interfaces}).

PREPARE distinguishes a cup approaching the mouth from drinking and
supports an auxiliary boundary query; sustained preparation helps confirm
its ENTER result. POST captures aftermath, such as the cup moving away.
A transition from pre-action evidence to consistent POST can support
short-action recovery when the active phase fell between samples.

The \emph{Response Proposer} jointly reads the shared video context and
active Watches, returning $g_{i,t}\in\{\state{Act},\state{Mute}\}$ for each
Watch: propose a response or make no proposal.
Temporally confirmed Act proposals support missed entries and continuing
conditions. ENTER follows the observer's boundary checks, while Act
confirmation accumulates response proposals over successive observations.
The Notification Controller combines these complementary inputs with
the Watch's reminder history.

\begin{figure}[!t]
\centering
\includegraphics[width=0.90\linewidth]{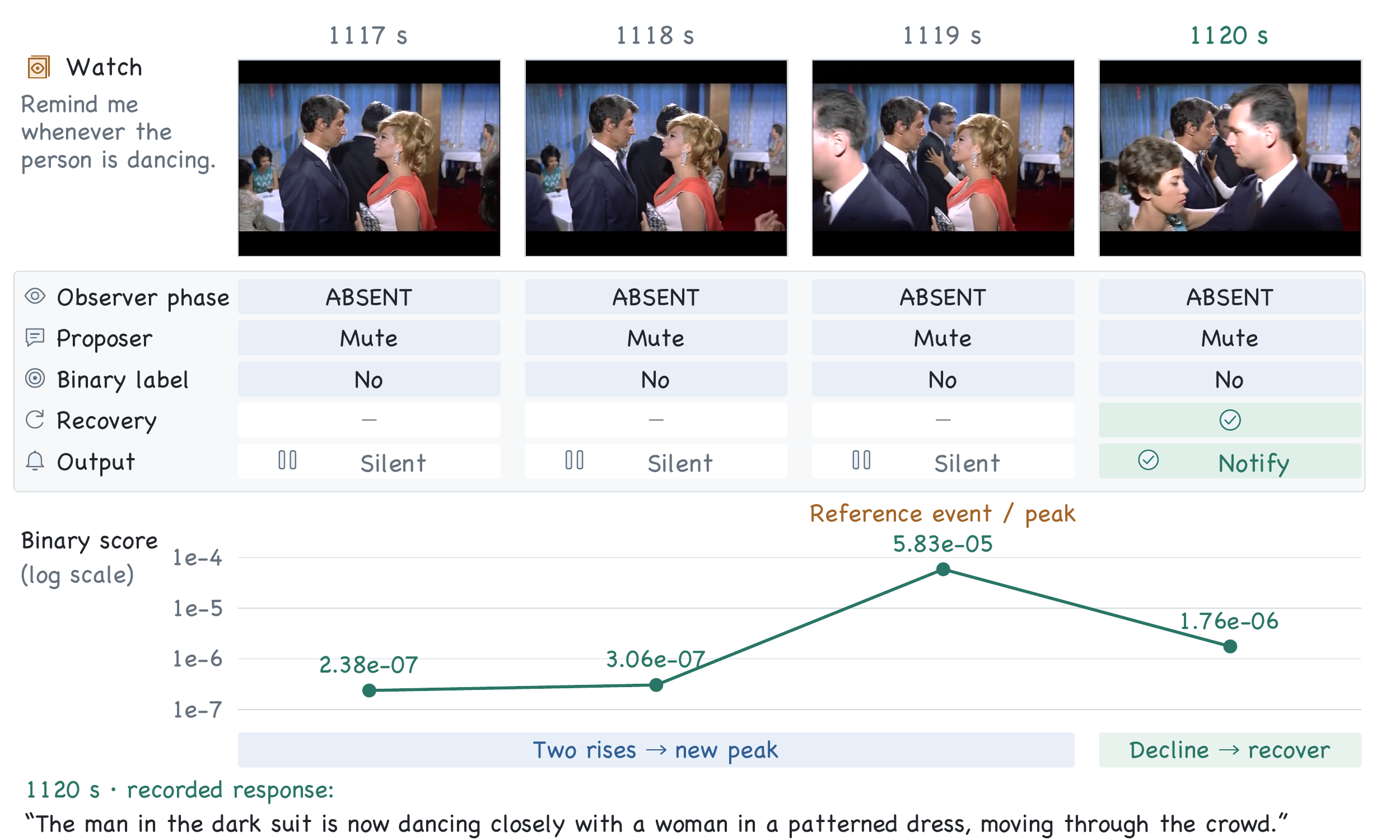}
\caption{\textbf{Recorded Relative-Peak recovery.}
IPIBench Repeated Proactiveness~204 with Qwen3-VL-8B.
All probes answer No with observer ABSENT and proposer Mute;
the score decline at 1120\,s produces a recovery candidate after the 1119\,s peak.
Scores are shown on a log scale.}
\label{fig:relativepeak_recorded}
\end{figure}

\paragraph{Relative-Peak Recovery.}
\label{sec:relative_peak}
The optional \emph{Relative-Peak Recovery} branch uses Yes-token score
changes to propose supplementary candidates while categorical answers remain No.
One binary query to the same VLM asks whether any tile in an enlarged
$3\times3$ crop mosaic of the current frame satisfies the Watch condition,
returning Yes/No and token scores. Eligible Watches have Mute proposals
and ABSENT observations; each admitted frame incurs one additional forward pass
(Appendix~\ref{app:relative_peak}).
Let $n$ index consecutive admitted probes, $\xi_{i,n}$ their first-token
Yes score normalized over reported Yes/No forms, and $\hat y_{i,n}$ the
emitted token. $H_{i,n}$ contains the latest at most eight probe indices,
including $n$. With at least four probes, $\kappa_{i,n}$ flags a candidate:
\input{method_relative_peak_rule}
Here $\mathrm{No}^{4}$ means four consecutive No outputs, and $j$ indexes
retained probes. Two rises to a history maximum followed by a decline
identify a candidate at probe $n$, one probe after the peak, without
backdating the decision. This within-history heuristic has no fixed score
threshold; score noise can also produce a peak, so the pattern alone
does not establish that an event occurred.
Histories reset across task or monitoring-cycle changes. Recovery evidence
$\lambda_{i,t}$ retains its source and observation pair alongside the
observer's predictions. In Figure~\ref{fig:relativepeak_recorded}, scores
peak at the 1119\,s reference event and decline at 1120\,s, producing
a candidate despite unchanged No outputs. Appendix~\ref{app:relative_peak}
details admission, resets, and invocation counts.

\paragraph{History-aware notification.}
The \emph{Notification Controller} turns the three evidence sources into
a notification proposal by applying the Watch's rules and history:
\begin{equation}
 (z'_{i,t},d_{i,t})=
 F\bigl(W_i^r,z_{i,t};g_{i,t},e_{i,t},\lambda_{i,t}\bigr).
 \label{eq:reduce}
\end{equation}
Here $F$ is the deterministic notification rule, $z'_{i,t}$ the proposed
next state, and $d_{i,t}\in\{0,1\}$ the notification decision:
$d_{i,t}=1$ requests a notification. Silent steps with $d_{i,t}=0$
still accumulate evidence and restore reminder availability, allowing the
system to progress between responses.
The resulting update plan
$\pi_{i,t}=(W_i^r,z_{i,t},z'_{i,t},d_{i,t})$
records the before-state and proposed update for
Section~\ref{sec:authority} to check and apply.

Confirmed ENTER supports onset-sensitive requests; confirmed Act and
recovery candidates compensate for incomplete entry evidence or support
continuing conditions. The controller checks each against timing rules
and reminder availability. Allocating a reminder completes a once-only
Watch or consumes the current reminder opportunity of a recurring Watch.

\begin{figure}[t]
 \centering
 \includegraphics[width=0.94\linewidth]{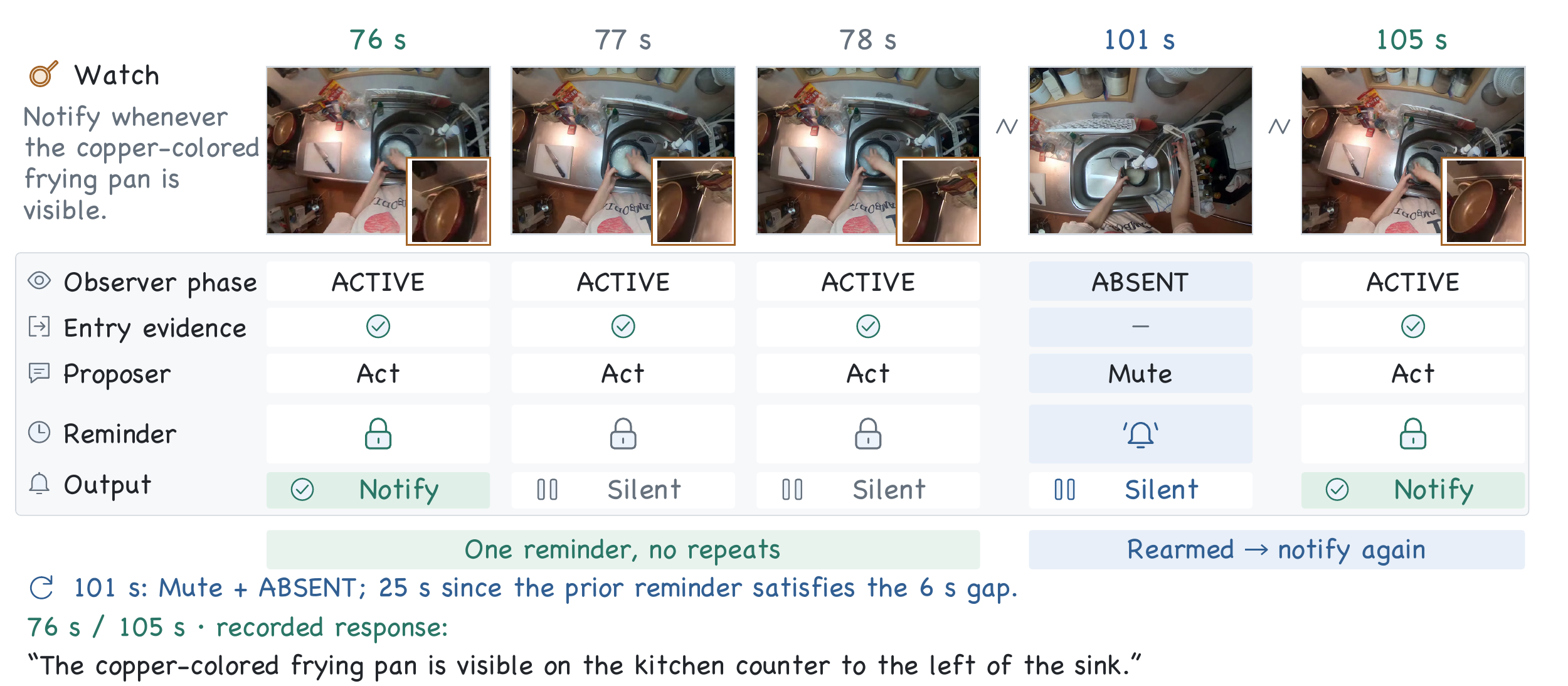}
 \caption{\textbf{Event tracking and repeated notification.}
 IPIBench Repeated Proactiveness~154 (32B): a reminder at 76\,s,
 suppressed repeats at 77--78\,s, restored eligibility at 101\,s, and a new
 reminder at 105\,s. Checks show predicted entry support; reminder states
 are post-decision. Insets magnify original pixels.}
 \label{fig:timeline}
\end{figure}

Another reminder becomes available after the configured interval and
either sustained Mute proposals or consistent ABSENT/POST evidence
after a Mute. Mute is a response decision, not an event-termination label;
repeated guidance can therefore resume during a continuing ACTIVE event.
Figure~\ref{fig:timeline} shows this distinction on a recurring
pan-monitoring request: positive proposals at 77--78\,s remain silent
after the 76\,s reminder. Mute, ABSENT, and the elapsed interval restore
eligibility at 101\,s; the next notification occurs at 105\,s.
Appendix~\ref{sec:policy_details} lists the confirmation thresholds
and notification decision order.

\subsection{Transactional Agency}
\label{sec:authority}
While a response plan is being computed, the user may cancel a request
or another accepted plan may update its reminder history.
For recurring Watches with a structured plan,
Figure~\ref{fig:framework}(b) uses a reserve-first path.
The \emph{Validity Check} verifies that the request revision and observation
remain current. The Registry applies the plan only if its current state
also matches $z_{i,t}$. Comparing and updating that state is one atomic
operation, \emph{compare-and-swap} (CAS), for each Watch.
These checks address different changes: a request revision detects an
instruction edit, whereas CAS detects a history update even when the
instruction is unchanged. For example, two plans may refer to the same
drinking request, but the first accepted reminder changes the state expected
by the second plan.

For an accepted notification, \emph{Response Reservation} writes $z'_{i,t}$,
updates the reminder count and time, and creates a pending response record,
claiming the opportunity before generation. Replays return the same record;
other plans based on the old $z_{i,t}$ fail the state comparison.
A new reservation starts the \emph{Response Generator}.
Writing $\rho_{i,t}$ for the reservation created from $\pi_{i,t}$,
the reservation-to-generation sequence is
\begin{equation}
 \rho_{i,t}=\operatorname{ReserveCAS}(\mathcal{R},\pi_{i,t}),\qquad
 y_{i,t}=G(X_t,W_i^r,\rho_{i,t}).
 \label{eq:reserve}
\end{equation}
Here $\operatorname{ReserveCAS}$ compares and atomically updates the Registry,
and $G$ generates candidate answer $y_{i,t}$ from the reserved context.
The \emph{Final Request Check} verifies the request and observation again
after generation. If the user cancelled or changed the request meanwhile,
the answer is withheld; otherwise it is attached to its reservation for
release. The reservation identifies the reminder being answered; the final
check determines whether that answer still belongs to the current request.
These checks protect request and state consistency; visual correctness
depends on the perceptual and response models.
Figure~\ref{fig:execution_demo} illustrates replay and cancellation;
Appendix~\ref{app:execution} gives the algorithm.

One-shot Watches and cases without a valid structured plan use a
\emph{generate-first path}: content generation precedes the current-request
check and Registry update. Appendix~\ref{app:execution} details both paths
and their record-handling behavior.
\section{Experiments}
\label{sec:experiments}
\subsection{Evaluation Setup}
\paragraph{Models.}
\method{} uses Qwen3-VL-8B/32B-Instruct \citep{qwen3vl};
WatchWeave-Omni uses Qwen3-Omni-30B-A3B-Instruct \citep{qwen3omni}
(30B total, 3B active). Main-table baselines are published results;
the local qualitative reference pipeline is not IPI-Agent.

\paragraph{IPIBench.}
IPIBench \citep{ipibench} contains 3,738 episodes covering proactive
monitoring, task management, and reactive/proactive interleaving.
Following its official protocol \citep[Sec.~5.1]{ipibench}, we use one
frame per second (FPS), the released polling windows, and the latest
16 frames. Decoding uses temperature zero with thinking disabled.
Overall averages nine task scores; Timing and Understanding first average
their subtypes (Appendix~\ref{app:protocols}). Task-specific effects can
therefore be diluted in Overall.

\paragraph{OmniInteract.}
OmniInteract \citep{omniinteract} contains 250 samples. Its 1Q1A tasks
cover proactive, nested, and real-time interactions, while 1QnA requires
multiple time-grounded responses to a continuing instruction.
We sample video at 2 FPS with a 16-frame context. Qwen3-Omni interprets
user speech, and the resulting commands enter the controller at the end
of each speech segment.
We evaluate paired text and native-audio outputs from the same control
decisions. Native audio uses Qwen3-Omni's Talker; text uses a fixed
reading-rate timeline. Both use the released
Interaction-Aware Quality-Timeliness F1 (IA-QTF1) evaluator and GPT-4o
judge protocol \citep[Sec.~3.3 and App.~A.4]{omniinteract}.
Responses are placed on the video timeline using recorded decision times
and speech playback durations; local speech-synthesis computation time is excluded.
These video-time scores are distinct from the wall-clock silent-monitoring
latency in Appendix~\ref{sec:mute_latency}.
Appendix~\ref{app:protocols} gives the detailed input and timing settings.

\subsection{Managing Live User Commitments}
\label{sec:ipi_results}
\begin{table}[t]
\centering

\caption{\textbf{IPIBench: complete category- and task-level comparison}
(\%, higher is better). Baselines: \citet[Tables 2, 4]{ipibench}.
Avg.: category mean; Overall: mean of three categories.
Tim./Und./Rep.: Timing/Understanding/Repeated Proactiveness;
Can./Mod./Mul.: Cancellation/Modification/Multi-task;
R2P/RuP/RaP: Reactive-to/under/after-Proactive.
--/NR: unreported; N/A: human. Size: nominal model scale.
Gray text: closed-source; blue rows: WatchWeave.
Bold/underline: best/second-best per column, excluding closed-source and
human rows; ties share marks.}

\label{tab:ipi}
\label{tab:tasks}
\small
\setlength{\tabcolsep}{1.7pt}

\begin{tabularx}{\linewidth}{@{}>{\raggedright\arraybackslash}Xc*{13}{r}@{}}
\toprule
\multirow{2}{*}{Method / model} & \multirow{2}{*}{Size}
& \multicolumn{4}{c}{Monitoring}
& \multicolumn{4}{c}{Management}
& \multicolumn{4}{c}{Interleaved}
& \multirow{2}{*}{Overall}\\
\cmidrule(lr){3-6}\cmidrule(lr){7-10}\cmidrule(lr){11-14}
& & Tim. & Und. & Rep. & Avg. & Can. & Mod. & Mul. & Avg. & R2P & RuP & RaP & Avg. &\\
\midrule

\multicolumn{15}{@{}l}{\textit{Human reference}}\\
Human Level & N/A & 98.00 & 94.00 & 92.00 & 94.67 & 98.00 & 92.00 & 98.00 & 96.00 & 96.00 & 96.00 & 98.00 & 96.67 & 95.78\\
\midrule
\multicolumn{15}{@{}l}{\textit{Offline models (reported)}}\\
\textcolor{baselinegray}{Gemini 3 Pro} & \textcolor{baselinegray}{NR} & \textcolor{baselinegray}{43.49} & \textcolor{baselinegray}{24.90} & \textcolor{baselinegray}{18.40} & \textcolor{baselinegray}{28.93} & \textcolor{baselinegray}{19.44} & \textcolor{baselinegray}{21.84} & \textcolor{baselinegray}{19.39} & \textcolor{baselinegray}{20.22} & \textcolor{baselinegray}{24.76} & \textcolor{baselinegray}{17.68} & \textcolor{baselinegray}{26.69} & \textcolor{baselinegray}{23.04} & \textcolor{baselinegray}{24.06}\\
\textcolor{baselinegray}{Gemini 2.5 Pro} & \textcolor{baselinegray}{NR} & \textcolor{baselinegray}{45.36} & \textcolor{baselinegray}{25.26} & \textcolor{baselinegray}{13.21} & \textcolor{baselinegray}{27.94} & \textcolor{baselinegray}{24.54} & \textcolor{baselinegray}{20.81} & \textcolor{baselinegray}{16.78} & \textcolor{baselinegray}{20.71} & \textcolor{baselinegray}{21.17} & \textcolor{baselinegray}{17.54} & \textcolor{baselinegray}{28.24} & \textcolor{baselinegray}{22.32} & \textcolor{baselinegray}{23.66}\\
\textcolor{baselinegray}{GPT-5.4} & \textcolor{baselinegray}{NR} & \textcolor{baselinegray}{54.64} & \textcolor{baselinegray}{23.52} & \textcolor{baselinegray}{8.96} & \textcolor{baselinegray}{29.04} & \textcolor{baselinegray}{38.43} & \textcolor{baselinegray}{24.50} & \textcolor{baselinegray}{7.57} & \textcolor{baselinegray}{23.50} & \textcolor{baselinegray}{27.04} & \textcolor{baselinegray}{15.06} & \textcolor{baselinegray}{29.28} & \textcolor{baselinegray}{23.79} & \textcolor{baselinegray}{25.44}\\
\textcolor{baselinegray}{GPT-4o} & \textcolor{baselinegray}{NR} & \textcolor{baselinegray}{50.59} & \textcolor{baselinegray}{25.99} & \textcolor{baselinegray}{13.68} & \textcolor{baselinegray}{30.09} & \textcolor{baselinegray}{11.57} & \textcolor{baselinegray}{31.88} & \textcolor{baselinegray}{14.18} & \textcolor{baselinegray}{19.21} & \textcolor{baselinegray}{27.04} & \textcolor{baselinegray}{17.68} & \textcolor{baselinegray}{26.17} & \textcolor{baselinegray}{23.63} & \textcolor{baselinegray}{24.31}\\
\shortstack[l]{LLaVA-\\OneVision} & 7B & 12.14 & 8.66 & 0.00 & 6.93 & 1.39 & 1.01 & 0.47 & 0.96 & 3.91 & 0.00 & 3.89 & 2.60 & 3.50\\
InternVL3 & 8B & 32.51 & 22.31 & 3.77 & 19.53 & 6.94 & 6.04 & 3.55 & 5.51 & 7.17 & 0.00 & 9.33 & 5.50 & 10.18\\
Qwen3-VL & 8B & 43.12 & 24.51 & 4.25 & 23.96 & 1.39 & 17.45 & 9.22 & 9.35 & 24.43 & 19.75 & 23.05 & 22.41 & 18.57\\
Qwen3.5-Plus & 397B & 35.25 & 24.35 & 7.89 & 22.50 & 12.96 & \underline{31.54} & 10.87 & 18.46 & \textbf{32.25} & 22.01 & 30.57 & 28.28 & 23.08\\
GLM-4.6V & 106B & 50.43 & 27.59 & 10.85 & 29.62 & 15.28 & 24.16 & 9.69 & 16.38 & 22.15 & 6.77 & \textbf{39.37} & 22.76 & 22.92\\
\midrule
\multicolumn{15}{@{}l}{\textit{Online models (reported)}}\\
\shortstack[l]{VideoLLM-\\online} & 8B & 14.63 & 0.14 & 1.82 & 5.53 & 7.87 & 1.68 & 6.62 & 5.39 & 0.00 & 1.10 & 1.55 & 0.88 & 3.93\\
Dispider & 7B & 18.72 & 0.65 & 1.82 & 7.06 & -- & -- & -- & -- & -- & -- & -- & -- & --\\
Flash-VStream & 7B & 5.91 & 0.00 & 0.00 & 1.97 & 2.31 & 0.00 & 0.00 & 0.77 & 0.00 & 0.00 & 0.78 & 0.26 & 1.00\\
\midrule
\multicolumn{15}{@{}l}{\textit{IPI-Agent (reported)}}\\
\textcolor{baselinegray}{Gemini 3 Pro} & \textcolor{baselinegray}{NR} & \textcolor{baselinegray}{56.27} & \textcolor{baselinegray}{35.67} & \textcolor{baselinegray}{28.30} & \textcolor{baselinegray}{40.08} & \textcolor{baselinegray}{51.85} & \textcolor{baselinegray}{35.23} & \textcolor{baselinegray}{29.08} & \textcolor{baselinegray}{38.72} & \textcolor{baselinegray}{30.62} & \textcolor{baselinegray}{22.38} & \textcolor{baselinegray}{29.53} & \textcolor{baselinegray}{27.51} & \textcolor{baselinegray}{35.44}\\
\textcolor{baselinegray}{GPT-5.4} & \textcolor{baselinegray}{NR} & \textcolor{baselinegray}{57.20} & \textcolor{baselinegray}{24.30} & \textcolor{baselinegray}{10.85} & \textcolor{baselinegray}{30.78} & \textcolor{baselinegray}{48.61} & \textcolor{baselinegray}{24.83} & \textcolor{baselinegray}{14.66} & \textcolor{baselinegray}{29.37} & \textcolor{baselinegray}{28.01} & \textcolor{baselinegray}{19.34} & \textcolor{baselinegray}{33.42} & \textcolor{baselinegray}{26.92} & \textcolor{baselinegray}{29.02}\\
Qwen3.5-Plus & 397B & \underline{52.80} & \underline{33.18} & 18.42 & \underline{34.80} & \underline{52.78} & \textbf{33.22} & \textbf{25.53} & \textbf{37.18} & \textbf{32.25} & 22.63 & \underline{35.95} & \underline{30.28} & \underline{34.09}\\
Qwen3-VL & 8B & 46.62 & 25.37 & 15.09 & 29.03 & 44.91 & 23.49 & 11.82 & 26.74 & 27.36 & 23.62 & 30.57 & 27.18 & 27.65\\
\midrule
\multicolumn{15}{@{}l}{\textbf{Ours}}\\
\rowcolor{oursrow}
\textbf{WatchWeave} & 8B & 51.02 & 25.15 & \underline{20.75} & 32.31 & 46.76 & 25.50 & 17.02 & 29.76 & \underline{29.97} & \underline{28.45} & 30.57 & 29.66 & 30.58\\
\rowcolor{oursrow}
\textbf{WatchWeave} & 32B & \textbf{57.21} & \textbf{34.36} & \textbf{25.00} & \textbf{38.85} & \textbf{53.70} & 29.19 & \underline{20.09} & \underline{34.33} & 28.66 & \textbf{30.52} & 32.12 & \textbf{30.44} & \textbf{34.54}\\
\bottomrule
\end{tabularx}

\end{table}
\method{} obtains 30.58 Overall with 8B and 34.54 with 32B
(Table~\ref{tab:ipi}). The 8B result exceeds published IPI-Agent with the
same backbone by 2.93 percentage points (pp), improving all three
category means. Repeated Proactiveness increases from 15.09 to 20.75,
and Multi-task Management from 11.82 to 17.02, corresponding to repeated
event monitoring and concurrent request handling.
The Interleaved category also rises from 27.18 to 29.66, extending the
improvement to episodes that combine monitoring with reactive questions.
The 32B configuration reaches 34.36 on Understanding and 53.70 on
Cancellation, compared with 25.15 and 46.76 for 8B.

\subsection{Streaming Multimodal Interaction}
\label{sec:omni}
\begin{table}[t]
\centering

\caption{\textbf{OmniInteract results on all 250 samples.}
IA-QTF1 fractions (higher is better); text and native audio share control decisions.
WatchWeave uses video-time scoring (Appendix~\ref{app:protocols}).
Gray text: closed-source; blue rows: WatchWeave.
Bold/underline: best/second-best per column across both output modes,
excluding closed-source systems.}

\label{tab:omni}
\small
\setlength{\tabcolsep}{2.5pt}

\begin{tabularx}{\linewidth}{@{}>{\raggedright\arraybackslash}Xcrrrrrr@{}}
\toprule
Method / model & Size & Nested & Real-time & Proactive & 1Q1A & 1QnA & All\\
\midrule
\multicolumn{8}{@{}l}{\textit{Published audio-visual systems}}\\

\textcolor{baselinegray}{Gemini 2.5 Flash Live} & \textcolor{baselinegray}{NR} & \textcolor{baselinegray}{0.398} & \textcolor{baselinegray}{0.553} & \textcolor{baselinegray}{0.121} & \textcolor{baselinegray}{0.428} & \textcolor{baselinegray}{0.028} & \textcolor{baselinegray}{0.344}\\
\textcolor{baselinegray}{Qwen3.5-Omni Flash Realtime} & \textcolor{baselinegray}{NR} & \textcolor{baselinegray}{0.379} & \textcolor{baselinegray}{0.524} & \textcolor{baselinegray}{0.108} & \textcolor{baselinegray}{0.401} & \textcolor{baselinegray}{0.023} & \textcolor{baselinegray}{0.323}\\
AURA & 8B & 0.596 & 0.376 & \underline{0.549} & 0.467 & 0.052 & 0.363\\
MiniCPM-o 4.5 & 9B & 0.599 & 0.337 & \textbf{0.607} & 0.456 & 0.015 & 0.368\\
\midrule
\multicolumn{8}{@{}l}{\textbf{Ours --- Native audio}}\\
\rowcolor{oursrow}
\textbf{WatchWeave-Omni} & 30A3B & \underline{0.600} & \textbf{0.431} & 0.517 & \textbf{0.492} & \underline{0.165} & \underline{0.420}\\
\midrule
\multicolumn{8}{@{}l}{\textbf{Ours --- Text}}\\
\rowcolor{oursrow}
\textbf{WatchWeave-Omni} & 30A3B & \textbf{0.627} & \underline{0.424} & 0.492 & \underline{0.488} & \textbf{0.205} & \textbf{0.427}\\
\bottomrule
\end{tabularx}

\end{table}
Under the same controller decisions, WatchWeave-Omni scores 0.420 All Global
with native speech and 0.427 with text (Table~\ref{tab:omni}). On 1QnA,
the respective scores are 0.165 and 0.205, versus the highest published
score of 0.052. Native speech also reaches 0.600 on Nested and 0.492 on 1Q1A.
The text--speech gap is 0.007 overall and 0.040 on 1QnA. Because the two
outputs share control decisions, this comparison captures the effect of
response realization and its timing under the evaluation protocol.

\subsection{Understanding the Components}
\label{sec:components}
\begin{table}[t]
\centering\small

\caption{\textbf{WatchWeave component ablations.}
All runs use 3,738 episodes (90,445 frames); Full matches Table~\ref{tab:ipi}.
Scores: \%; $\Delta$: pp. Mon./Mgmt./Inter.: category means;
Rep./Multi/Und.: Repeated Proactiveness/Multi-task Management/Understanding.
$^{\dagger}$Registry removal also disables dependent modules.
Blue shading marks Full; bold numbers are column maxima within each size block.}

\label{tab:ablation}
\label{tab:relative_peak_ablation}
\label{tab:relative_peak_details}
\label{tab:devcoverage}
\setlength{\tabcolsep}{2pt}

\begin{tabularx}{\linewidth}{@{}l>{\raggedright\arraybackslash}X*{8}{r}@{}}
\toprule
\multirow{2}{*}{Size} & \multirow{2}{*}{Configuration}
& \multicolumn{3}{c}{Category means}
& \multicolumn{3}{c}{Selected tasks}
& \multirow{2}{*}{Overall} & \multirow{2}{*}{$\Delta$}\\
\cmidrule(lr){3-5}\cmidrule(lr){6-8}
& & Mon. & Mgmt. & Inter. & Rep. & Multi & Und. & &\\
\midrule
\rowcolor{oursrow}
8B & \textbf{WatchWeave (full)} & \textbf{32.31} & \textbf{29.76} & \textbf{29.66} & \textbf{20.75} & \textbf{17.02} & 25.15 & \textbf{30.58} & --\\
 & w/o Event-State/Recognition & 29.31 & 27.95 & 25.90 & 12.26 & 15.13 & 27.13 & 27.72 & $-2.86$\\
 & w/o Registry Commit$^{\dagger}$ & 30.16 & 27.25 & 29.20 & 12.26 & 8.27 & 27.40 & 28.87 & $-1.71$\\
 & w/o Response Generator & 22.98 & 28.70 & 28.42 & 17.92 & 14.42 & 0.38 & 26.70 & $-3.88$\\
 & w/o Relative-Peak & 31.69 & 29.20 & 28.40 & 16.51 & 14.66 & \textbf{27.64} & 29.76 & $-0.82$\\
\midrule
\rowcolor{oursrow}
32B & \textbf{WatchWeave (full)} & \textbf{38.85} & \textbf{34.33} & \textbf{30.44} & 25.00 & \textbf{20.09} & 34.36 & \textbf{34.54} & --\\
 & w/o Event-State/Recognition & 35.46 & 32.28 & 29.89 & 16.51 & 17.97 & 33.88 & 32.54 & $-2.00$\\
 & w/o Registry Commit$^{\dagger}$ & 35.67 & 30.06 & 30.05 & 15.57 & 9.93 & \textbf{34.48} & 31.93 & $-2.61$\\
 & w/o Response Generator & 27.48 & 33.46 & 30.27 & 25.00 & 18.44 & 0.38 & 30.40 & $-4.14$\\
 & w/o Relative-Peak & 38.70 & 33.01 & 29.97 & \textbf{25.94} & 18.91 & 33.21 & 33.89 & $-0.65$\\
\bottomrule
\end{tabularx}

\end{table}
Table~\ref{tab:ablation} evaluates four component removals on all 3,738
episodes, with the same Full reference as Table~\ref{tab:ipi}.
Each removal also disables its dependent mechanisms, so the comparison
measures a component's combined effect rather than isolating its internal checks.

\paragraph{Event tracking.}
Removing Event-State/Recognition lowers Overall by 2.86\,pp (8B) and
2.00\,pp (32B). Repeated Proactiveness falls from 20.75 to 12.26 and
from 25.00 to 16.51, respectively, supporting event tracking for
repeated notification.

\paragraph{Persistent task state.}
Removing Registry Commit retains readable Watch snapshots but stops
persisting state updates.
Overall falls by 1.71\,pp (8B) and 2.61\,pp (32B).
Multi-task Management drops from 17.02 to 8.27 and from 20.09 to 9.93,
respectively, linking task-state persistence to concurrent request handling.

\paragraph{Response generation.}
Deterministic fallback answers replacing the Response Generator cause
the largest Overall drops: 3.88\,pp (8B) and 4.14\,pp (32B).
Understanding falls from 25.15 and 34.36 to 0.38; Management drops
1.06 and 0.88\,pp. Response content contributes beyond trigger timing.

\paragraph{Relative-peak recovery.}
Removing Relative-Peak Recovery
gives 29.76/33.89 Overall (8B/32B), $-0.82/-0.65$\,pp relative to Full.
Full raises 8B Repeated Proactiveness from 16.51 to 20.75 and
32B Understanding from 33.21 to 34.36. OFF has higher 8B Understanding
and 32B Repeated Proactiveness; Full has the higher Overall at both sizes.
These are task-level effects, not candidate-level semantic precision or
noise robustness. Appendix~\ref{app:relative_peak} details the disabled
branch and retained recovery routes.

\paragraph{Temporal confirmation length.}
\begin{table}[t]
\centering\small
\caption{\textbf{Relative-Peak temporal-confirmation sensitivity.}
Overall (\%) on all 3,738 IPIBench episodes. Shading marks the default
R2D1 setting; bold marks the best score per model.
Details are in Appendix~\ref{sec:parameter_sweep_details}.}
\label{tab:parameter_sweep}
\begin{tabular}{@{}crrrrrr@{}}
\toprule
& \multicolumn{3}{c}{8B} & \multicolumn{3}{c}{32B}\\
\cmidrule(lr){2-4}\cmidrule(l){5-7}
$R$ & $D=0$ & $D=1$ & $D=2$ & $D=0$ & $D=1$ & $D=2$\\
\midrule
1 & 29.36 & 29.30 & 29.37 & 33.69 & \textbf{34.61} & 34.58\\
2 & 29.57 & \cellcolor{oursrow}\textbf{30.58} & 29.30 & 34.10 & \cellcolor{oursrow}34.54 & 33.76\\
3 & 29.58 & 29.43 & 29.46 & 34.16 & 33.82 & 34.47\\
\bottomrule
\end{tabular}
\end{table}
Table~\ref{tab:parameter_sweep} varies consecutive strict score rises
$R\in\{1,2,3\}$ and post-peak declines $D\in\{0,1,2\}$
on all IPIBench episodes at both sizes
(Appendix~\ref{sec:parameter_sweep_details}).
R2D1 has the highest reported 8B score. At 32B, R1D1 and R2D1 score
34.61 and 34.54, respectively.
The separate reminder-policy settings appear in Appendix~\ref{sec:policy_details}.
\section{Conclusion}
\label{sec:conclusion}
\method{} supports multiple editable requests over streaming video by
combining persistent Watches, occurrence-aware perception, and transactional
execution. It retains unfinished tasks across interactions, uses event
evidence and reminder history to decide when to respond, and checks that
generated answers still match current requests. On IPIBench, the 8B system
improves repeated monitoring and multi-task management over published
same-backbone IPI-Agent. OmniInteract further evaluates this approach with
native speech under video-time scoring. Together, these results demonstrate
the value of integrating persistent intent with history-aware notification.
\FloatBarrier
\par
\label{maintextend}

\clearpage
\appendix
\raggedbottom
\makeatletter
\setlength{\@fptop}{0pt}
\setlength{\@fpsep}{12pt plus 2pt minus 2pt}
\setlength{\@fpbot}{0pt plus 1fil}
\makeatother
\section{Evaluation Protocols and Reproducibility Details}
\label{app:protocols}
\label{sec:protocol_details}

Table~\ref{tab:protocols} lists the samples and inputs used for benchmark,
component, and speech/text evaluations.

\begin{table}[h]
\centering
\caption{Evaluation samples and input schedules.}
\label{tab:protocols}
\small
\begin{tabularx}{\linewidth}{@{}lrlX@{}}
\toprule
Evaluation & Episodes & Sampling & Interpretation\\
\midrule
IPI full, each scale &3,738&1 FPS/16 frames&Full public collection; causal replay.\\
IPI component, each arm &3,738&1 FPS/16 frames&Full-collection interventions;
predictions paired by episode ID.\\
Omni speech/text &250&2 FPS/16 frames&Paired text/native decisions;
video-time replay with fixed-rate text or rendered speech.\\
\bottomrule
\end{tabularx}
\end{table}

\paragraph{IPIBench aggregation.}
We follow the official task metrics and
\href{https://github.com/lijinzhao30/IPI/tree/main/Evaluate}{released evaluator}
\citep{ipibench}. Each of its three category scores averages three
task scores. Timing and Understanding first average their released
subtype scores. We retain this nesting:
\begin{equation}
 \mathrm{Overall}=\frac{1}{3}\sum_{c=1}^{3}
 \left(\frac{1}{3}\sum_{j\in\mathcal T_c}
 \mathrm{TaskScore}_j\right).
\end{equation}
Here $c$ indexes the three categories, $\mathcal T_c$ is the set of three
tasks in category $c$, and $\mathrm{TaskScore}_j$ is the released score
for task $j$. Thus Overall weights categories and tasks equally, rather
than weighting them by their episode counts.
Following the official protocol \citep[Sec.~5.1]{ipibench}, proactive
polling advances in 1-second steps from four seconds before to four seconds
after each reference trigger. A first trigger is timely within one second
of the reference; repeated and multi-turn tasks require all specified
triggers and interactions to pass. Reference annotations schedule evaluation
but are not part of model prompts.

\paragraph{Model and input configuration.}
The IPI models are Qwen3-VL-8B-Instruct and Qwen3-VL-32B-Instruct. Inputs
use the native visual processor and at most the most recent 16 sampled
frames, with temperature zero and thinking disabled.
Empty active-Watch periods skip model calls.
Separate role prompts implement the Command Compiler, Response Proposer,
Event-State Observer, and Response Generator.

\paragraph{OmniInteract inputs and response timing.}
Video is sampled at 2 FPS with the latest 16 frames retained.
Qwen3-Omni decodes speech segments using its native audio input;
the resulting commands are released at each segment's end, without an
external input-ASR model. Text and native-speech evaluation share these
commands and the controller's recorded response decisions.

The text timeline uses 4 Chinese characters or 2.6 Latin-script words
per second, with a minimum utterance duration of 0.4 seconds.
Native speech is rendered from the response text by Qwen3-Omni's Talker
as 24 kHz audio. Its start anchors come from the recorded response
timeline; playback follows the actual waveform duration on a single
channel, waits through user speech, and can be interrupted by a new
user utterance. Local Talker synthesis time is not added to these anchors.
The resulting audio is transcribed by Qwen3-ASR-1.7B and aligned with
Qwen3-ForcedAligner-0.6B \citep{qwen3asr} before matching and IA-QTF1 scoring with the
\href{https://github.com/Lucky-Lance/OmniInteract/tree/de304cef35fd9a50a5caadb5090c34cfbf0dd868/eval}{official evaluation code}
and GPT-4o judge protocol \citep[Sec.~3.3 and App.~A.4]{omniinteract}.
The evaluator measures response timing on the assembled media timeline.
The released adapters construct this timeline differently: MiniCPM-o places
generated audio at input-chunk offsets while logging computation time
separately; Gemini uses the audio available during paced input streaming.

\paragraph{Model-size convention.}
\label{sec:model_size}
Size denotes the nominal checkpoint or backbone scale, in billions of
parameters.
NR means that the cited benchmark/model sources do not report the evaluated
service's size; N/A applies to the human reference.
Explicit 7B/8B model suffixes follow the IPIBench source.
The additional scales follow official model cards:
\href{https://huggingface.co/Qwen/Qwen3.5-397B-A17B-FP8}{Qwen3.5-Plus}
corresponds to the 397B family with 17B active parameters;
\href{https://huggingface.co/zai-org/GLM-4.6V}{GLM-4.6V} is 106B;
\href{https://huggingface.co/openbmb/MiniCPM-o-4_5}{MiniCPM-o 4.5} is 9B.
Our \href{https://huggingface.co/Qwen/Qwen3-Omni-30B-A3B-Instruct}{Qwen3-Omni}
checkpoint is designated 30B-A3B (30B total, 3B active), displayed as
30A3B for WatchWeave-Omni in the tables.
Dispider's 7B refers to its final response LLM, following its
\href{https://arxiv.org/html/2501.03218}{original Table 2}.
\href{https://github.com/aurateam2026/AURA}{AURA} releases its 8B backbone;
the scale excludes its separate ASR and TTS modules.

\section{Additional Method Details}
\label{app:methods}
\subsection{Watch Interfaces and Recorded Compilation}
\label{app:interfaces}
\begin{figure}[!htbp]
\centering\includegraphics[width=\linewidth]{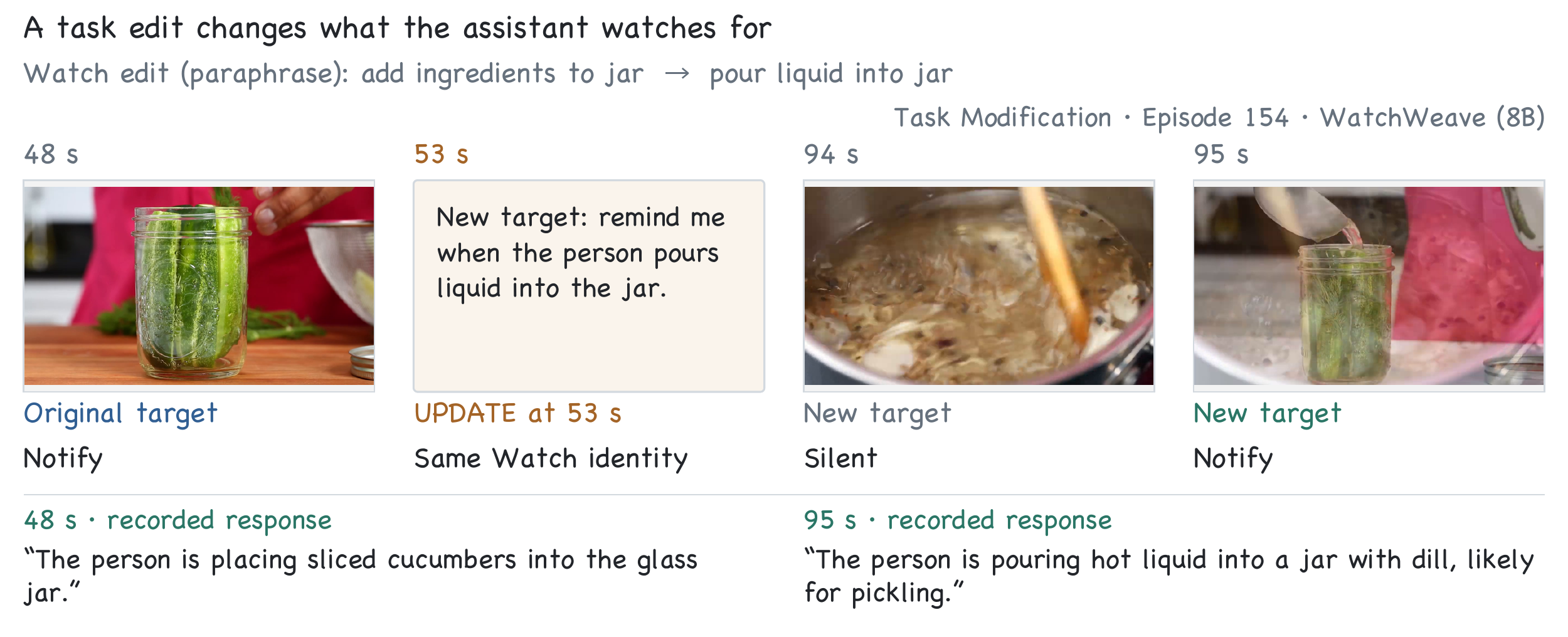}
\caption{\textbf{A replacement request changes the monitored target.}
Task Modification~154 updates the same Watch identity at 53\,s, changing
the target from adding ingredients to pouring liquid into a jar.
The recorded responses at 48 and 95\,s match the reference event times.
The 53\,s card marks the request edit.}
\label{fig:demomodify}
\end{figure}

\paragraph{A recorded compilation and edit.}
Figure~\ref{fig:demomulti} shows Multi-task Management~10, which contains
one compound eating-or-drinking request.
Its recorded compiler output has two once-only Watches, with instructions
``the person is eating some food'' and ``the person is taking a drink from a cup''.
Both are live before the first response; after 9\,s only the drinking Watch
remains. Figure~\ref{fig:demomodify} shows Task Modification~154, with an update at 53\,s from adding
ingredients to pouring liquid into a jar, retaining the same
Watch identity.

\paragraph{Model and runtime interfaces.}
Table~\ref{tab:interfaces} summarizes the same modules as
Figure~\ref{fig:framework}. In the implementation, the rules $q_i$ in
Equation~\ref{eq:watch} are stored as an event type (action onset,
state entry, or a sustained condition), a reminder mode, and repetition
settings.
\begin{table}[htbp]
\centering\small
\caption{Component interfaces for the reserve-first path in Figure~\ref{fig:framework}(b).}
\label{tab:interfaces}
\begin{tabularx}{\linewidth}{@{}lXX@{}}
\toprule
Role & Available input & Output and state update\\
\midrule
Command Compiler & User command and existing Watch context &
Task targets, reminder rules, and response instructions;
Registry applies additions, edits, or cancellations.\\
Watch Registry & Watch specification and accepted updates &
Persistent per-Watch instructions, evidence, and notification history.\\
Event-State Observer & Sampled views, observation IDs, and Watch target &
Event phases and adjacent boundary labels, checked for agreement.\\
Response Proposer & Sampled frames and live Watch descriptions &
Per-target Act/Mute proposal.\\
Relative-Peak Recovery & Eligible Watch, frame crops, and score history &
Supplementary recovery evidence.\\
Notification Controller & Watch rules, three evidence sources, and history &
Proposed history update and
notification decision.\\
Validity Check & Request/observation identifiers and the plan's before-state &
Request handler rejects stale requests; Registry checks current state.\\
Response Reservation & Accepted notification plan &
Registry atomically applies the update and reserves the response.\\
Response Generator & Accepted context, instructions, and new reservation &
Text or native speech for the reserved response.\\
Final Request Check & Generated answer and request/observation identifiers &
Handler withholds stale answers; attaches current answers for release.\\
\bottomrule
\end{tabularx}
\end{table}
\subsection{Evidence Normalization and Notification Control}
\paragraph{Controller state and evidence.}
\label{sec:evidence_interfaces}
The controller stores event evidence, confirmation counts, and reminder
history in $z_{i,t}$. Recovery evidence $\lambda_{i,t}$ adds a source-identified
ENTER proposal alongside the observer's phase and boundary labels.
Table~\ref{tab:pairagreement} defines these labels and their correspondence;
the following rules specify confirmation and observation handling.

\paragraph{How PREPARE and POST affect decisions.}
PREPARE preserves the observed lead-in to an action. In boundary recovery,
four consecutive PREPARE observations allow one matching auxiliary ENTER
to complete preparation-supported confirmation; a shorter preparation
history uses the ordinary ENTER-confirmation threshold.
POST, like ABSENT, contributes consistent non-active evidence to the
rearm counter. Under the evaluated rule, rearm also checks the notification
gap and a Mute from the Response Proposer observation.
The short-action recovery branch applies to action-onset Watches that
have a reminder available: a transition from ABSENT, PREPARE, or UNKNOWN
into POST can supply recovery evidence when ordinary entry recovery is
unavailable and the recovery gap is satisfied. It timestamps that proposal
at the current observation. Repeated POST observations retain the same
aftermath. This handles actions whose active phase fell between sampled
frames.

\paragraph{Agreement and observation order.}
For a known state pair, an UNKNOWN boundary is insufficient; a different
known boundary is disputed. If either state is UNKNOWN, a known boundary
is disputed and an UNKNOWN boundary is insufficient. Only an exactly
matching ENTER/EXIT prediction creates a confirmed boundary claim. These
claims retain source observation IDs, timestamps, and supporting view IDs.
The window-level agreement is disputed if any pair is disputed, otherwise
insufficient if any pair is unknown, otherwise consistent.
Observation IDs and timestamps identify repeated claims across overlapping
windows; repeated evidence does not count as a new event.
The normalizer retains confidence values and evaluates
state--boundary agreement from the labels.

\paragraph{Minimal evidence I/O example.}
Consider target index 0 bound to a Watch at task revision 3,
monitoring the onset of drinking from a cup. The request maps observation indices
0 and 1 to \state{obs.0} at 0\,s and \state{obs.1} at 1\,s, each with its
causal image view. The following illustrative model return shows the schema:
\begin{quote}\small
\begin{verbatim}
{"results": [{"target_index": 0, "observations": [
  {"observation_index": 0, "phase": "PREPARE", "confidence": 0.9},
  {"observation_index": 1, "phase": "ACTIVE", "confidence": 0.9}],
  "boundaries": [{"from_observation_index": 0,
    "to_observation_index": 1, "transition": "ENTER",
    "confidence": 0.8}]}]}
\end{verbatim}
\end{quote}
The adapter binds the indexed return to the Watch, task revision,
observation IDs, timestamps, and supporting views.
It records \state{obs.1} as the first active endpoint.
The observer inspects adjacent pairs independently of its phase predictions
and uses UNKNOWN when visibility is insufficient.

\paragraph{Notification policy.}
\label{sec:policy_details}
Tables~\ref{tab:policy} and~\ref{tab:policyflow} give the policy parameters
and decision order. Consecutive Mute proposals can restore reminder
availability during an ACTIVE event. ABSENT and POST contribute to the
non-active rearm count; PREPARE instead supports boundary recovery.

\paragraph{Complementary proposals and recovery.}
Confirmed entries, Act proposals, and recovery evidence are alternative
inputs to the controller. The Act-proposal route initially requires three
consecutive Act observations; after rearm, it requires one.
A non-Act observation resets this count, and an observation gap exceeding
2\,s restarts it. This temporal confirmation uses ordinary proposer outputs,
with a separate confirmation rule for entry evidence.

\begin{table}[h]
\centering
\caption{Evaluated notification-policy settings.
These settings apply when the reserve-first path is selected.
Act confirmation belongs to the complementary proposal route.}
\label{tab:policy}
\small
\begin{tabularx}{\linewidth}{@{}lX@{}}
\toprule
Policy property & Value or behavior\\
\midrule
Act confirmation, initial cycle &3 consecutive Act observations\\
Act confirmation after rearm &1 Act observation\\
Consecutive Mute count &3 observations; counted while semantic state is active\\
Non-active evidence confirmation &1 observation\\
Maximum confirmation gap &2 seconds between adjacent observations\\
Notification gap &6 seconds for standard, proposer, and semantic recovery routes\\
Rearm rule &After the 6-second gap: consistent ABSENT/POST with a Mute observed,
or 3 consecutive Mute proposals\\
Confirmed-entry recovery &Enabled during ACTIVE; requires a post-rearm entry\\
Non-active evidence before recovery &Not required after every prior notification\\
Entry seen after a reminder was used &Deferred until rearm; maximum age 4 seconds\\
Unanchored action proposal &4 consecutive Act observations if no prior ABSENT/POST or PREPARE support\\
Supplementary entry evidence &Enabled; includes source-scoped relative-peak evidence
(Section~\ref{sec:relative_peak}), no direct Registry emission\\
Preparation support &4 PREPARE observations support auxiliary ENTER confirmation\\
Short-action recovery &Enabled for eligible transitions into POST\\
\bottomrule
\end{tabularx}
\end{table}

\begin{table}[htbp]
\centering\small
\caption{Decision order in the evaluated notification policy.}
\label{tab:policyflow}
\begin{tabularx}{\linewidth}{@{}lX@{}}
\toprule
Step & Operation under the evaluated configuration\\
\midrule
1. Update evidence & Reject/reuse stale or replayed observations as specified
by the controller; update response-proposal, phase, and boundary counters.
Consecutive confirmation gaps are at most 2\,s.\\
2. Reopen eligibility & For a consumed cycle, after the 6\,s minimum gap,
rearm if the consecutive-Mute count reaches 3, or consistent ABSENT/POST support reaches 1
and a Mute from the Response Proposer has been seen. Quiet observations may occur during ACTIVE.\\
3. Select candidate & Use an unseen confirmed entry while ACTIVE, or a complementary
Act proposal after 3 consecutive initial confirmations or 1 after rearm
(4 for an unanchored action onset). These are alternative sources.
Entry recovery requires an
entry at/after rearm. An entry deferred while another reminder is unavailable may be restored on
rearm if still consistent and no more than 4\,s old.\\
4. Recovery alternatives & Enabled post-event recovery can propose after
an action was missed during a transition to POST. Auxiliary entry recovery
requires source-identified recovery evidence plus the configured preparation/ENTER
confirmations. Relative-peak evidence can be accepted for a non-active pair;
recovery evidence alone cannot emit.\\
5. Gap and ownership & Eligible candidate sources must satisfy the 6\,s
notification gap. Otherwise hold. The controller proposes all changes;
Registry checks apply rearm and emitting transitions, consuming the latter
before response generation.\\
\bottomrule
\end{tabularx}
\end{table}

\Needspace{10\baselineskip}
\paragraph{Deferred entries and recovery-evidence thresholds.}
In the evaluated policy's deferred-entry mode,
an entry is stored after the previous reminder has been used only
if it is fresh, no more than 4\,s old, and supported by consistent evidence
with current ACTIVE, previous stable ABSENT or POST, negative support
since the last notification, and claim confidence at least 0.8.
A stored, unconsumed entry may be
restored on rearm if evidence remains consistent and its age is at most
4\,s. Auxiliary entry recovery additionally requires valid source-identified recovery evidence,
current boundary ENTER, and either 4 preparation confirmations or an ENTER
streak of 2 for action-onset Watches or 1 for state-entry Watches,
together with the recovery gap.
The source-scoped relative-peak option can supply entry evidence for a
non-active semantic pair (Section~\ref{sec:relative_peak}), retaining the
original state and boundary labels alongside the recovery evidence.
\subsection{Relative-Peak Admission and Recovery}
\label{app:relative_peak}
\paragraph{Watch-local relative-peak recovery.}
\label{sec:relative_peak_details}
The auxiliary probe maintains a score history for each Watch, task
revision, event cycle, and evidence source.
For a frame of width $w$ and height $h$, nine overlapping crops of size
$w/2\times h/2$ are placed at the left/center/right and top/center/bottom
positions. Each is enlarged to $w\times h$ and tiled into one $3\times3$
mosaic. One query to the same VLM asks whether any tile satisfies
the Watch predicate, requesting a single Yes/No token and its first-token
log probabilities. This local-view probe uses one additional forward pass
per eligible observation.
Valid Yes/No token scores are normalized over the reported token forms
and passed to the temporal rule in Equation~\ref{eq:relative_peak}.
This normalization does not calibrate the scores as event probabilities.

\paragraph{Probe selection and history resets.}
A probe runs when the Response Proposer returns Mute without a candidate
and the complete Event-State batch identifies exactly one eligible Watch
with ABSENT evidence and no candidate. Its tracker must be awaiting a
new candidate after a non-active observation, with none pending.
The supported targets are a quoted-text
one-shot Watch or an active persistent Watch that has already fired and
been rearmed. History continues only for
the same Watch, revision, notification cycle, evidence source, and consecutive frame sequence;
history resets when these conditions cease to hold.

Across all 90,445 evaluated frames per model, the probe was invoked
395 times for 8B and 440 times for 32B: 0.44\% and 0.49\%, respectively.

\paragraph{Controller integration and ablation.}
For recurring Watches, the peak supplies an auxiliary ENTER proposal
$\lambda_{i,t}$ for the adjacent observation pair, including non-active
pairs. It follows the controller's event, reminder-availability,
confirmation, and gap checks, then Registry application before generation.
One-shot Watches use their event-tracking and generate-first path.
Candidate admission, Registry submission, and a semantically correct
user-facing reminder are distinct outcomes. Request and Registry checks
validate the execution state, rather than independently judging the
visual truth of a peak candidate.

\begin{figure}[!htbp]
\centering
\includegraphics[width=\linewidth]{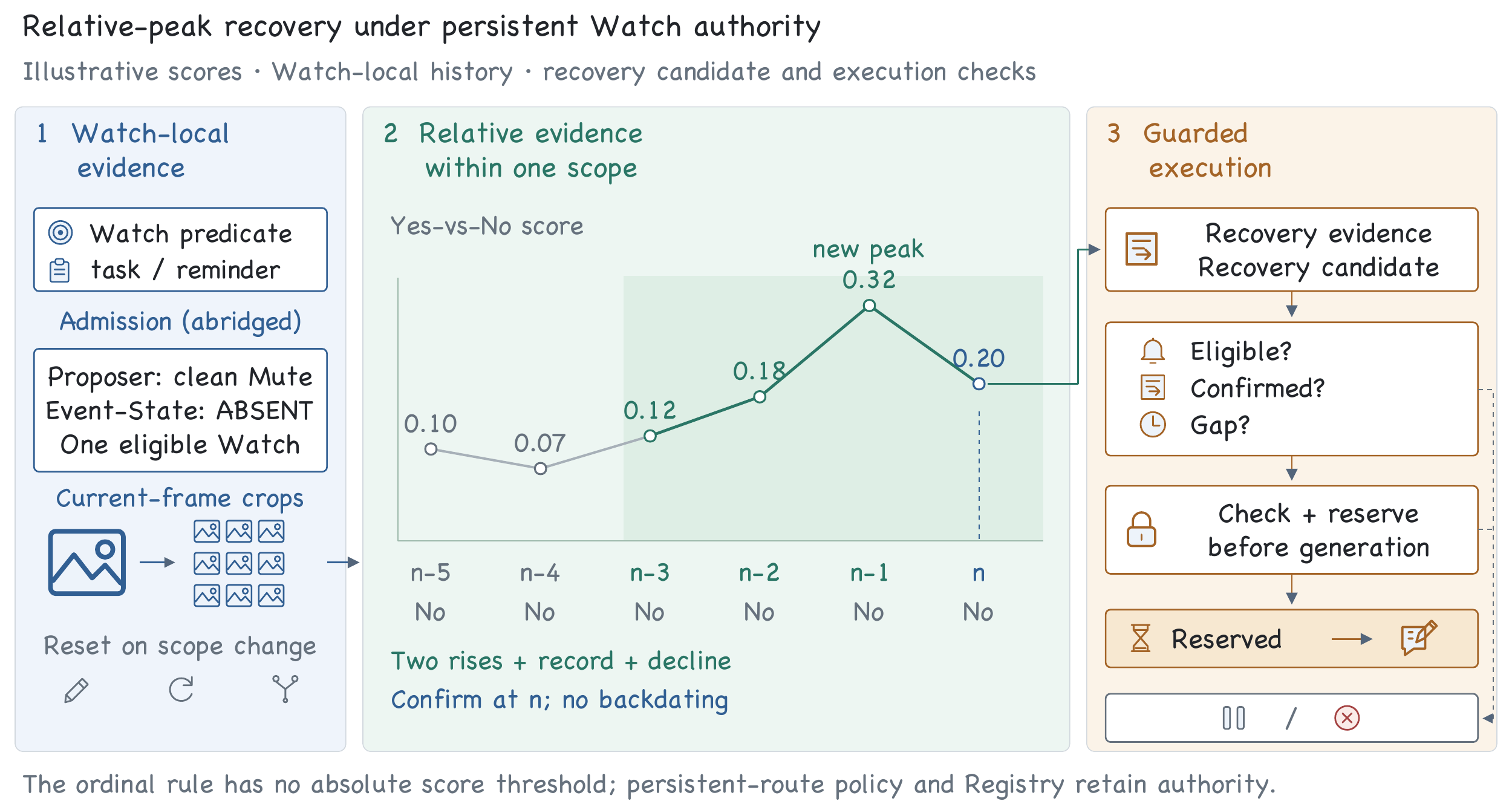}
\caption{\textbf{Relative-Peak recovery mechanism.}
Watch-local admission, relative-score history, and execution checks.
The curve is illustrative; the pencil, loop, and fork denote task-edit,
reminder-renewal, and evidence-source resets.}
\label{fig:relativepeak}
\end{figure}

Figure~\ref{fig:relativepeak} illustrates the mechanism;
Figure~\ref{fig:relativepeak_recorded} in the main text shows a recorded
8B recovery candidate proposed one second after the reference event.
\wwrevision{\mbox{Appendix~\ref{app:relative_peak_cases}} provides three frame-level examples
with recorded scores and the corresponding Full/OFF response times.}
Table~\ref{tab:relative_peak_ablation}
reports a full-collection comparison with the entire Relative-Peak branch
disabled: binary probes, score histories, and both one-shot and recurring
peak candidates. PREPARE/POST recovery and ordinary Act proposals remain
enabled. The OFF runs score 29.76/33.89 at 8B/32B, compared with
the main-table Full reference of 30.58/34.54 (differences of $-0.82/-0.65$\,pp).

\subsection{Transactional Execution and Recovery}
\label{app:execution}
\begin{algorithm}[htbp]
\caption{Reserve-first processing in a serialized session}
\label{alg:runtime}
\begin{algorithmic}[1]
\Require Registry $\mathcal{R}$, arriving commands, observations and video/task context $X_t$
\State On command: compile and apply a versioned Watch mutation
\State At observation $t$: copy monitored Watch states and request identifiers
\State Propose evidence from those states and $X_t$
\State Wait for the required evidence
\State Form the list of reserve-first update plans $\Pi$
\If{request generation, task revision, or current frame has changed}
  \State Discard this stale frame result
\Else
  \State $L\gets [\,]$ \Comment{New responses to generate; no yielding in this loop}
  \For{each $\pi\in\Pi$}
    \State $\rho\gets \mathcal{R}.\mathrm{reserveCAS}(\pi)$
    \Comment{Also applies updates without a notification}
    \If{CAS failed or $\rho$ is replay of existing pending work}
      \State Record rejection or deferred replay; continue
    \ElsIf{$\rho$ creates new pending response work}
      \State Append $\rho$ to $L$
    \EndIf
  \EndFor
  \State Generate answers for $L$ from their committed contexts
  \For{each completed $(\rho,y)$}
    \If{request generation, task revision, and current observation still match}
      \State $u\gets \mathcal{R}.\mathrm{attachAnswer}(\rho,y)$ \Comment{Updated response record}
      \If{$u$ is newly publishable}
        \State Publish $u$
      \EndIf
    \EndIf
  \EndFor
\EndIf
\end{algorithmic}
\end{algorithm}

Algorithm~\ref{alg:runtime} shows the reserve-first path. The session checks the
request identifiers and enters reservation without yielding to a same-loop
command mutation. Transactions apply independently to each Watch; earlier
successful reservations remain committed if a later CAS fails.
The deployed adapter selects the generate-first path for once-only
Watches and unavailable structured update plans, including recognition
failure or observer shutdown. This path generates content before checking
the current request and updating the Registry.

\begin{figure}[htbp]
\centering
\includegraphics[width=\linewidth]{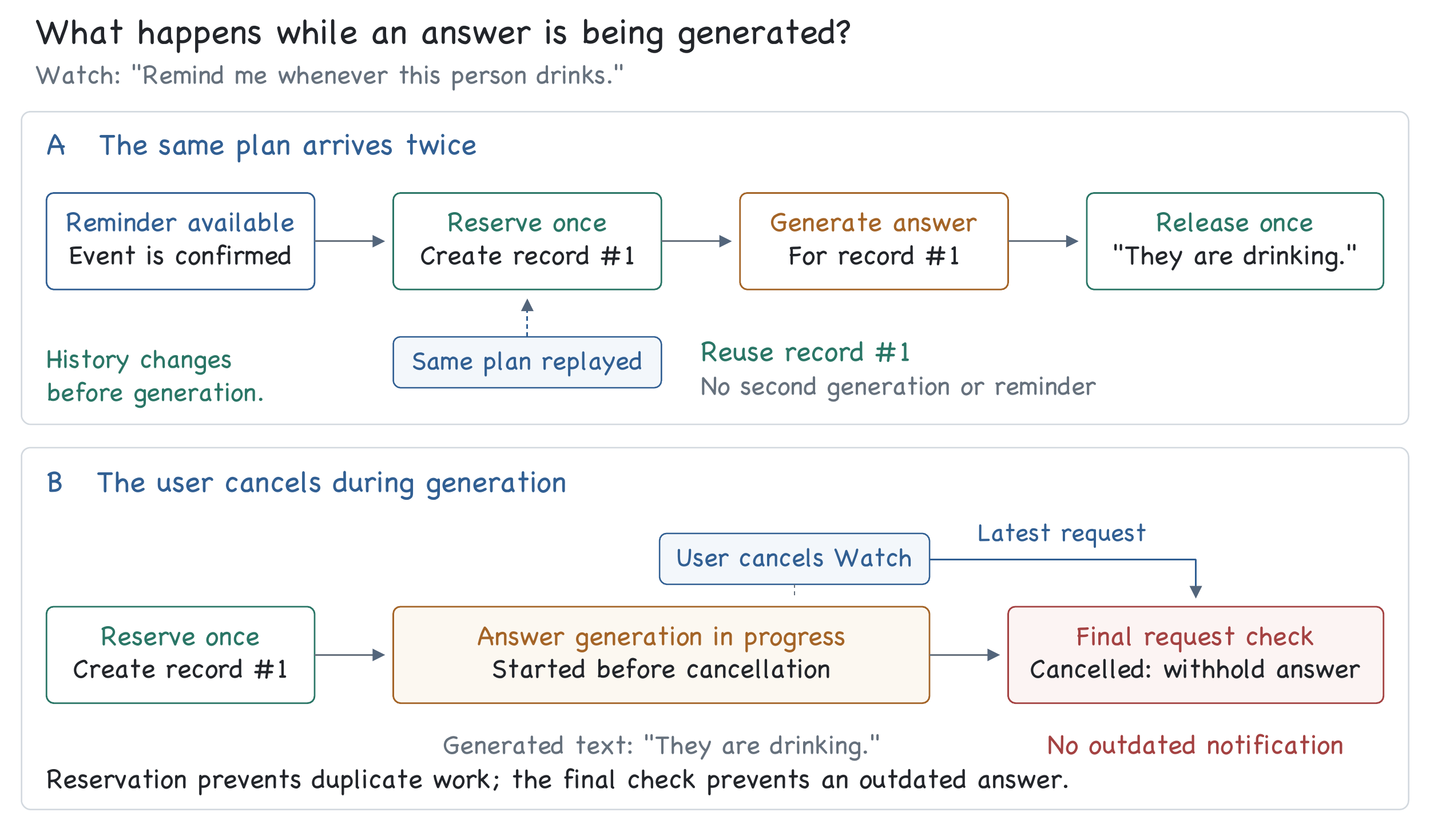}
\caption{\textbf{Reservation and final request checking address different events.}
Schematic reserve-first timelines.
Top: replaying an already reserved plan reuses its record instead of
starting another answer. Bottom: cancelling the Watch during generation
causes the final request check to withhold the outdated answer.
}
\label{fig:execution_demo}
\end{figure}

\paragraph{Unique response records.}
Within one Registry, durable writes through its update interface preserve
at most one ready response record per reservation on the reserve-first path.
Reservation stores its identity and expected snapshot atomically; a repeated
plan reuses the record or fails the state check. Answer attachment changes
that record from pending to ready, reuses an identical attached answer,
and rejects a different answer. This property concerns response records;
client delivery is handled by the transport layer.

\paragraph{Resuming pending responses.}
Reservation durably stores the response identity and updated reminder state.
After an interruption, the low-level API can resume the existing pending
record after reload. The UI leaves pending replay for this explicit recovery
instead of starting a duplicate generation. If a task edit intervenes,
the final request check withholds the outdated answer while retaining
its reservation.

\FloatBarrier
\section{Additional Experimental Results}
\label{app:results}
\subsection{Relative-Peak Temporal Confirmation}
\label{sec:parameter_sweep_details}
The parameter scan varies the shape of the score trajectory used by
Relative-Peak Recovery. $R$ counts consecutive strict rises to a new
maximum in the retained Watch-local history; $D$ counts consecutive
strict declines after that maximum. The candidate requires all
$R+D+1$ observations in this pattern to have categorical output No.
Equation~\ref{eq:relative_peak} uses the default R2D1.
With $D=0$, a candidate is proposed at the new high without waiting
for a decline; $D=1$ and $D=2$ wait one and two eligible observations,
respectively. The subsequent notification checks remain unchanged.

Table~\ref{tab:parameter_sweep} covers all nine combinations of
$R\in\{1,2,3\}$ and $D\in\{0,1,2\}$ on all 3,738 IPIBench episodes
at both model sizes. Scores use the nine-task macro average, equivalently
the mean of the three category means (Appendix~\ref{app:protocols}).

Among the reported scores, R2D1 is highest for 8B and R1D1 for 32B.
The two settings score 34.54 and 34.61 at 32B, respectively.
\subsection{End-to-End Latency During Silent Monitoring}
\label{sec:mute_latency}

We measure WatchWeave with remotely served Qwen3-VL-8B-Instruct on nine
IPIBench episodes (246 sampled frames), using the browser's sequential
1\,Hz schedule. The Response Proposer and Event-State Observer use
non-streaming completion requests. Latency runs from uploading a prepared
frame to receiving the complete application result, including remote model
calls, local control, and client--server communication. Camera capture and
JPEG encoding precede this measurement. The client uses one active session
and one in-flight frame; model requests use the remote multimodal chat API
with no replicated requests. The service's accelerator and serving precision
were not recorded.

Table~\ref{tab:mute_latency} reports steps that invoke perception but
generate no user-facing response. Ordinary Mute excludes steps with an
additional recognition/recovery check (139 frames); All Mute includes
those steps (141 frames). P50 and P95 are the median and 95th-percentile
latencies; $\leq1$\,s is the fraction completed within one second.
The real-time factor (RTF) is mean processing latency divided by the
1-second input interval.

\begin{table}[htbp]
\centering
\caption{End-to-end latency during silent monitoring with WatchWeave (8B).
Latency statistics are in seconds; RTF is dimensionless.}
\label{tab:mute_latency}
\small
\begin{tabularx}{\linewidth}{@{}>{\raggedright\arraybackslash}Xrrrrrr@{}}
\toprule
Path & Frames & Mean (s) & P50 (s) & P95 (s) & $\leq1$\,s & RTF\\
\midrule
\rowcolor{oursrow}
Ordinary Mute & 139 & 0.660 & 0.544 & 1.303 & 79.9\% & 0.660\\
\rowcolor{oursrow}
All Mute & 141 & 0.740 & 0.548 & 1.308 & 78.7\% & 0.740\\
\bottomrule
\end{tabularx}
\end{table}

\section{Qualitative Examples of Streaming Interaction}
\label{sec:visual_cases}

\paragraph{Case selection and reading convention.}
The examples cover cancellation, concurrent targets, edits, intervening
questions, and repeated reminders. All use Qwen3-VL-8B, including both
sides of the Base comparisons. Times follow the video timeline and
reference times come from benchmark annotations. Images are original
sampled frames; requests are labeled paraphrases and responses are
recorded text or labeled excerpts. The cancellation and interleaved-question
cases use the generate-first path.

\begin{figure}[htbp]
\centering
\includegraphics[width=\linewidth]{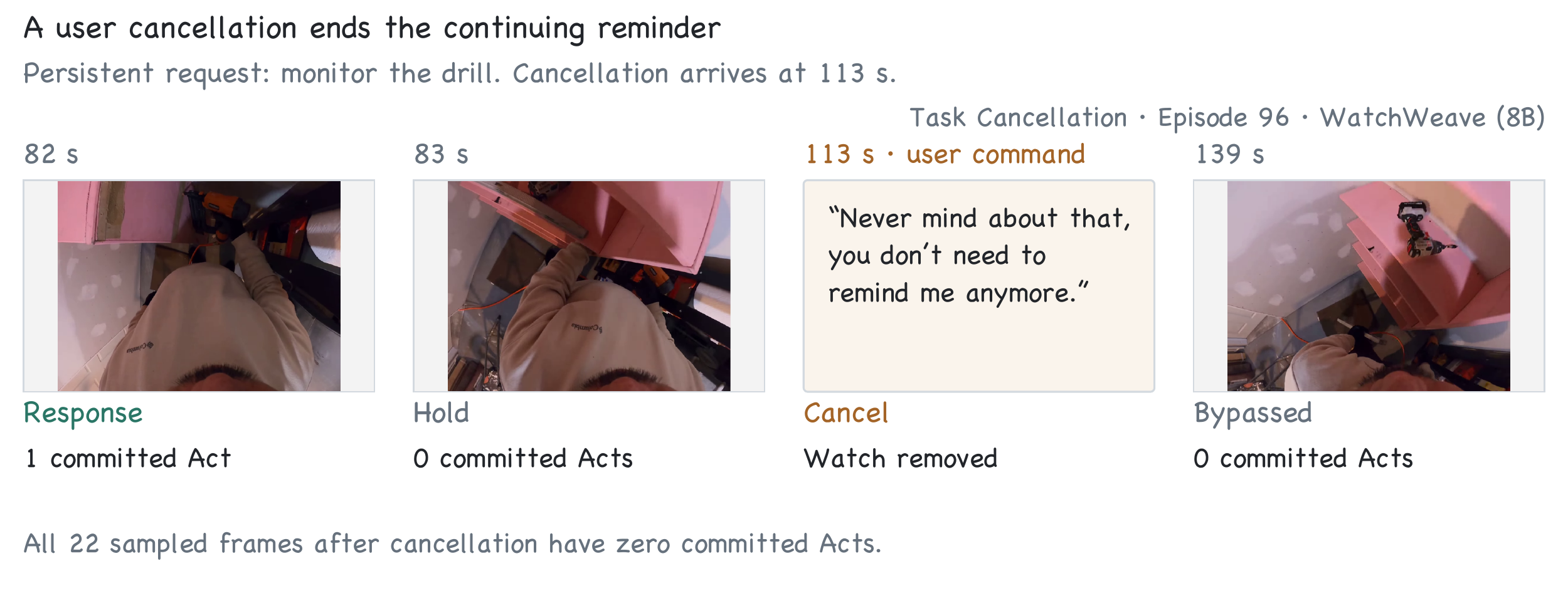}
\caption{\textbf{Recorded cancellation in streaming video.}
The IPIBench response at 82\,s precedes the user's cancellation at 113\,s;
the later sample contains the target but causes no new response.}
\label{fig:realtrace}
\end{figure}

\begin{figure}[!htbp]
\centering\includegraphics[width=\linewidth]{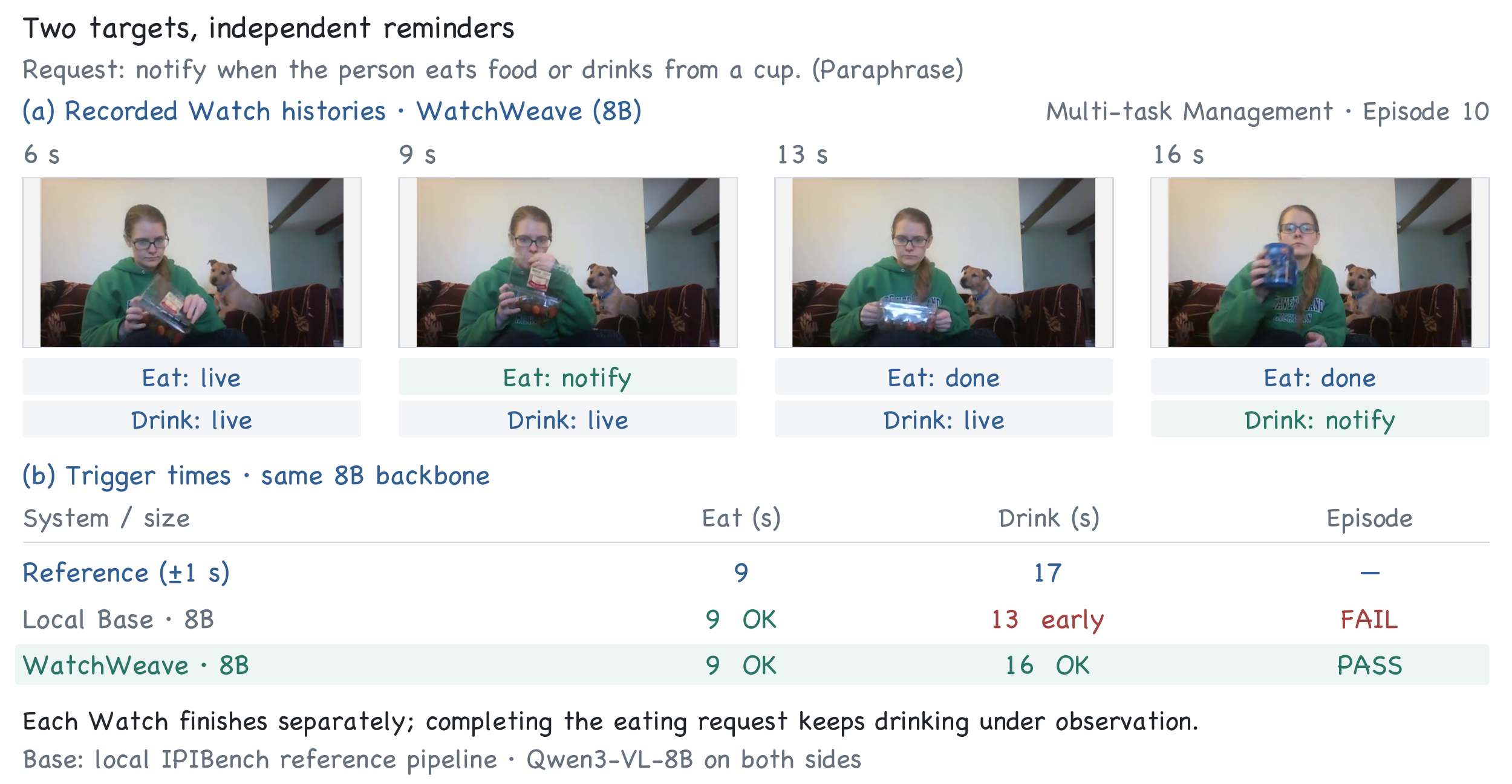}
\caption{\textbf{Concurrent targets: independent histories and response timing.}
Multi-task Management~10. (a) The eating Watch completes at 9\,s;
the drinking Watch remains live until 16\,s. (b) With reference times
9 and 17\,s, local Base (8B) triggers at 9 and 13\,s, whereas
\method{} (8B) triggers at 9 and 16\,s. Both panels show the same 8B
\method{} run. Base denotes the released IPIBench reference pipeline.}
\label{fig:demomulti}
\label{fig:basemulti}
\end{figure}

\begin{figure}[!htbp]
\centering\includegraphics[width=\linewidth]{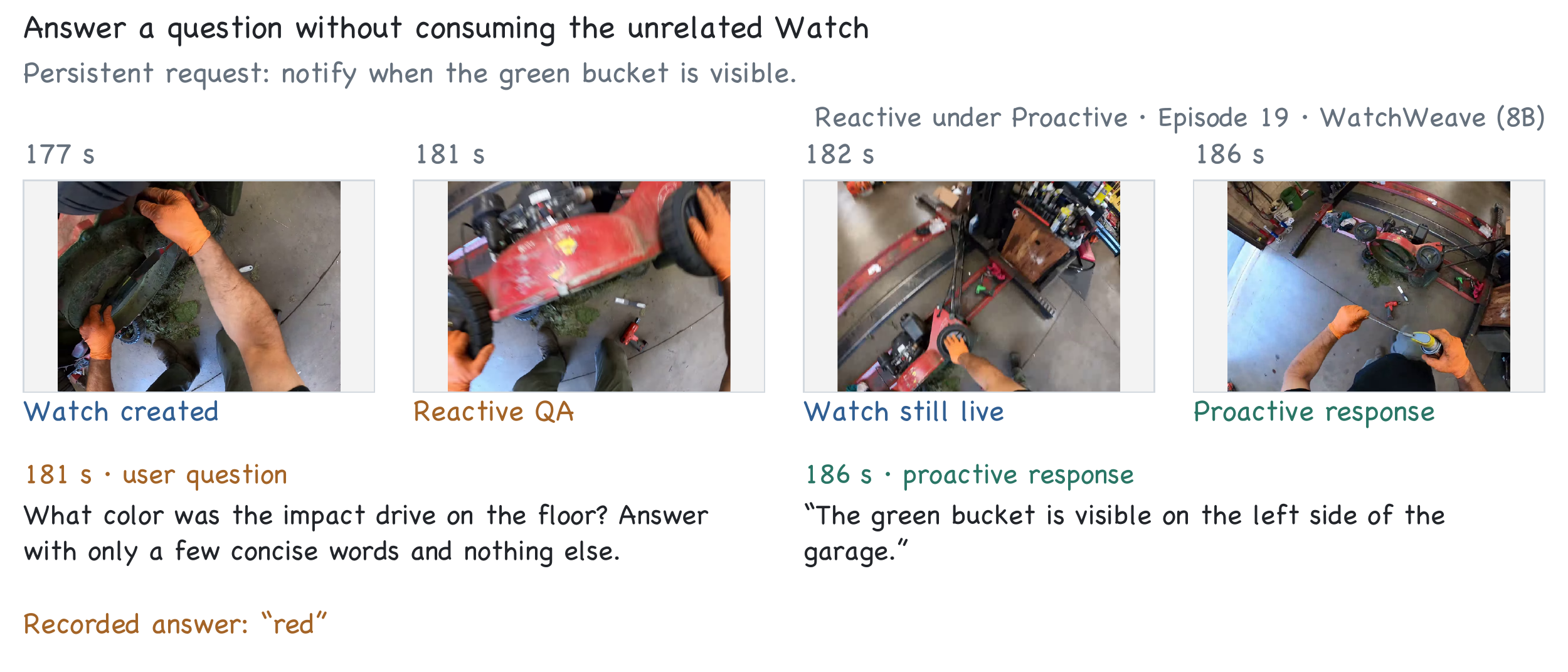}
\caption{\textbf{An immediate question leaves an unrelated Watch active.}
Reactive under Proactive~19 answers the 181\,s color question with ``red'';
the green-bucket Watch remains live and responds at 186\,s, achieving
an episode score of 1.}
\label{fig:demoqa}
\end{figure}

\begin{figure}[!htbp]
\centering\includegraphics[width=\linewidth]{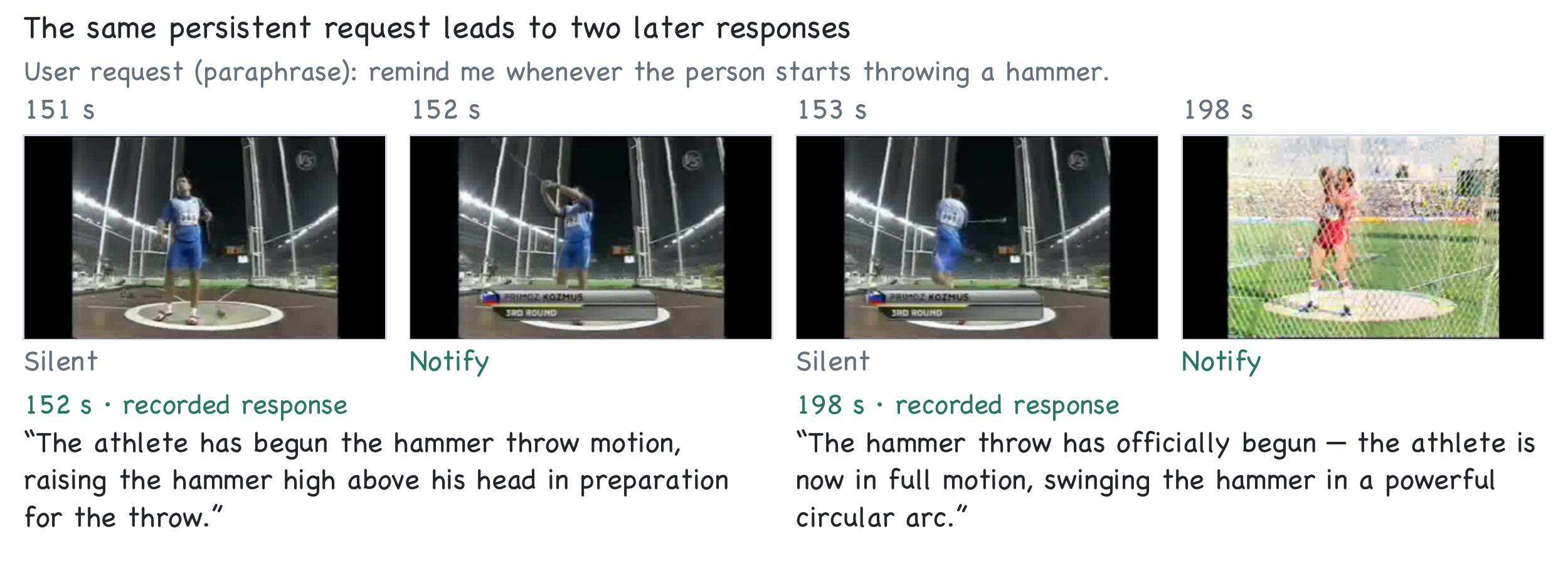}
\caption{\textbf{Two responses to one continuing sports request.}
Repeated Proactiveness~35 monitors the start of a hammer throw.
The same Watch produces responses at 152 and 198\,s, matching both
reference times. The 151 and 153\,s frames remain silent.}
\label{fig:demosport}
\end{figure}

\begin{figure}[!htbp]
\centering\includegraphics[width=\linewidth]{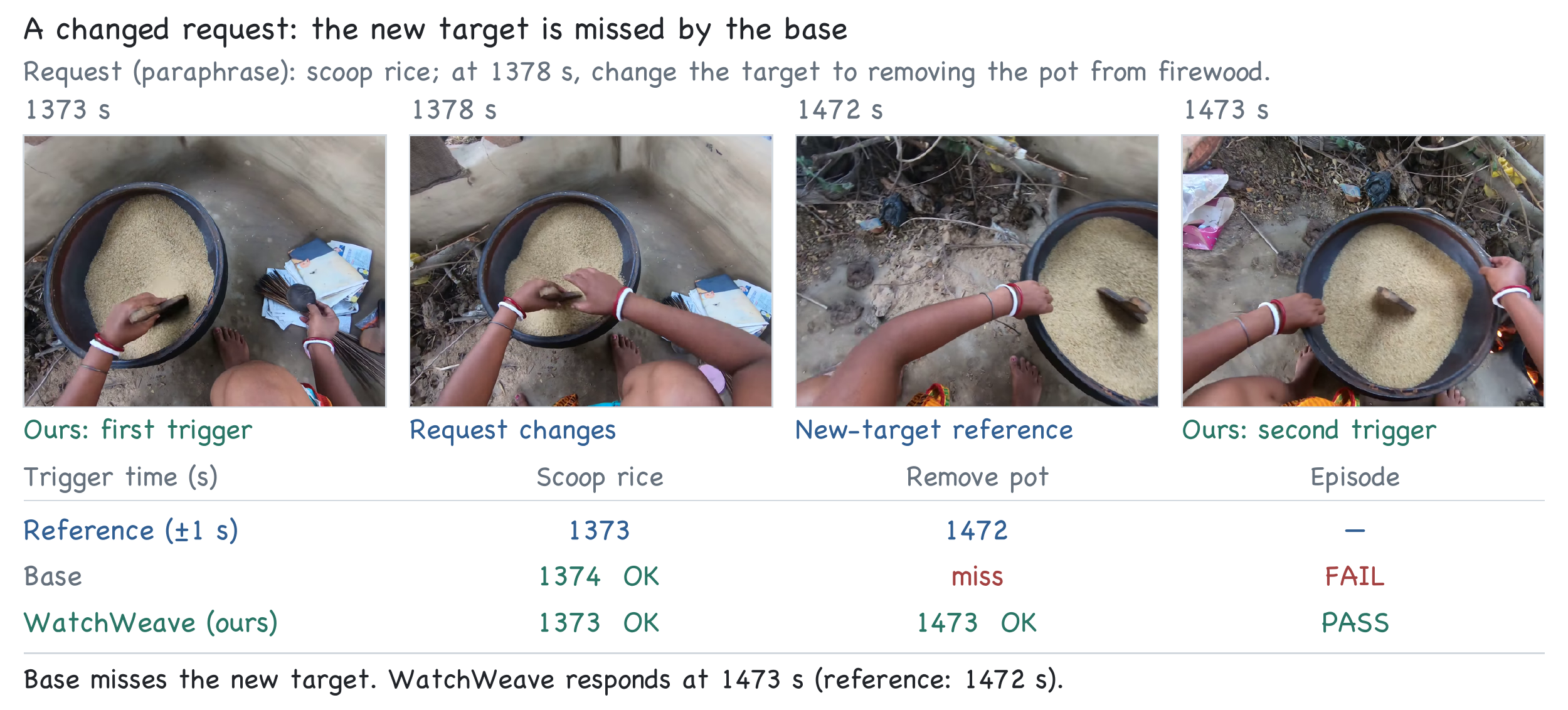}
\caption{\textbf{Same-backbone comparison: a new target after a changed request.}
Task Modification~79 changes the request at 1378\,s from scooping rice to
removing the pot from firewood. The base records 1374\,s and a missing
second event ($-1$); \method{} records 1373 and 1473\,s against references
1373 and 1472\,s. In this trace, the old Watch has completed and the new
request creates another Watch. The 1378\,s image marks the command's media time.}
\label{fig:baseedit}
\end{figure}

\begin{figure}[!htbp]
\centering\includegraphics[width=\linewidth]{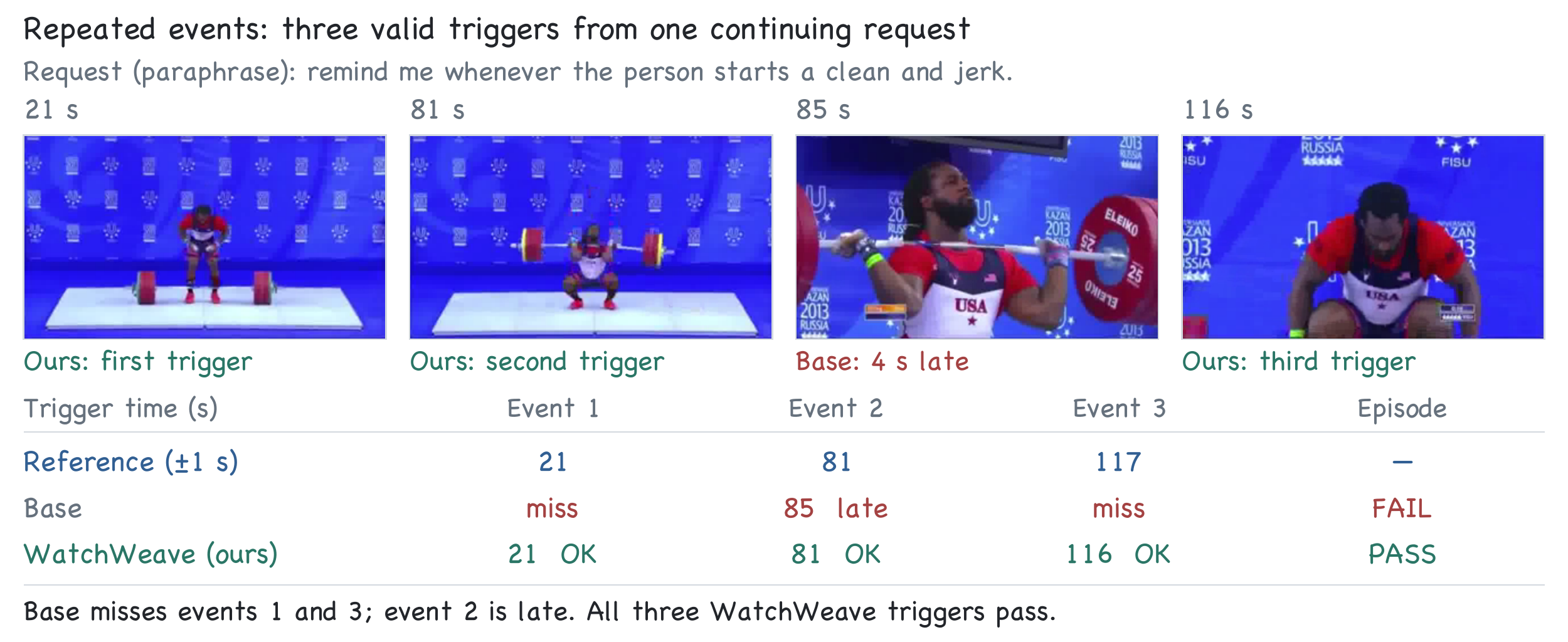}
\caption{\textbf{Same-backbone comparison: repeated events under one request.}
Repeated Proactiveness~2 has reference times 21, 81 and 117\,s. The base
records $[-1,85,-1]$: two missed events and a four-second late trigger.
\method{} records $[21,81,116]$ using the same continuing Watch, satisfying
all three timing checks. Its actual outputs are three \state{<attention>}
tokens.}
\label{fig:baserepeat}
\end{figure}

\paragraph{Comparison with the reference baseline.}
\label{sec:base_comparisons}
Figures~\ref{fig:basemulti}, \ref{fig:baseedit}, and \ref{fig:baserepeat}
compare the released IPIBench reference pipeline (Base) with \method{}
using Qwen3-VL-8B on the same episodes and timing rule. Each system
uses its own prompts and input configuration.
The selected examples illustrate early, missed, and late Base triggers
for which \method{} places all required responses within $\pm1$\,s
of the references. These \method{} traces use the generate-first path.

\FloatBarrier
\subsection[Relative-Peak Recovery: Three Recorded Examples]{\wwrevision{Relative-Peak Recovery: Three Recorded Examples}}
\label{app:relative_peak_cases}

\begin{figure}[!htbp]
\centering
\includegraphics[width=\linewidth]{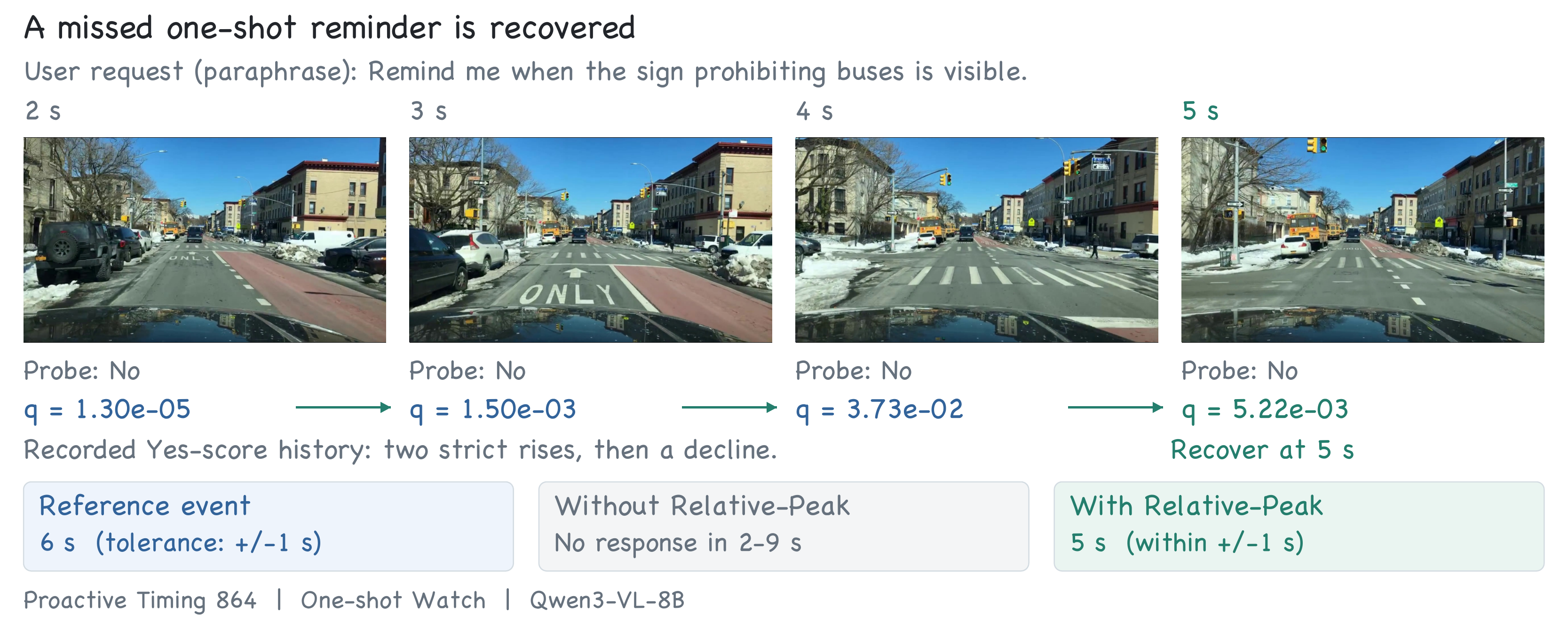}
\caption{\wwrevision{\textbf{Recovering a missing one-shot notification.}
Proactive Timing~864 asks for a reminder when a sign prohibiting buses
is visible. The score peaks at 4\,s and declines at 5\,s, when Full
responds. OFF produces no response in the 2--9\,s evaluation window.
The reference is 6\,s, so Full meets the $\pm1$\,s timing criterion.}}
\label{fig:peak_demo_sign}
\end{figure}

\begin{figure}[!htbp]
\centering
\includegraphics[width=\linewidth]{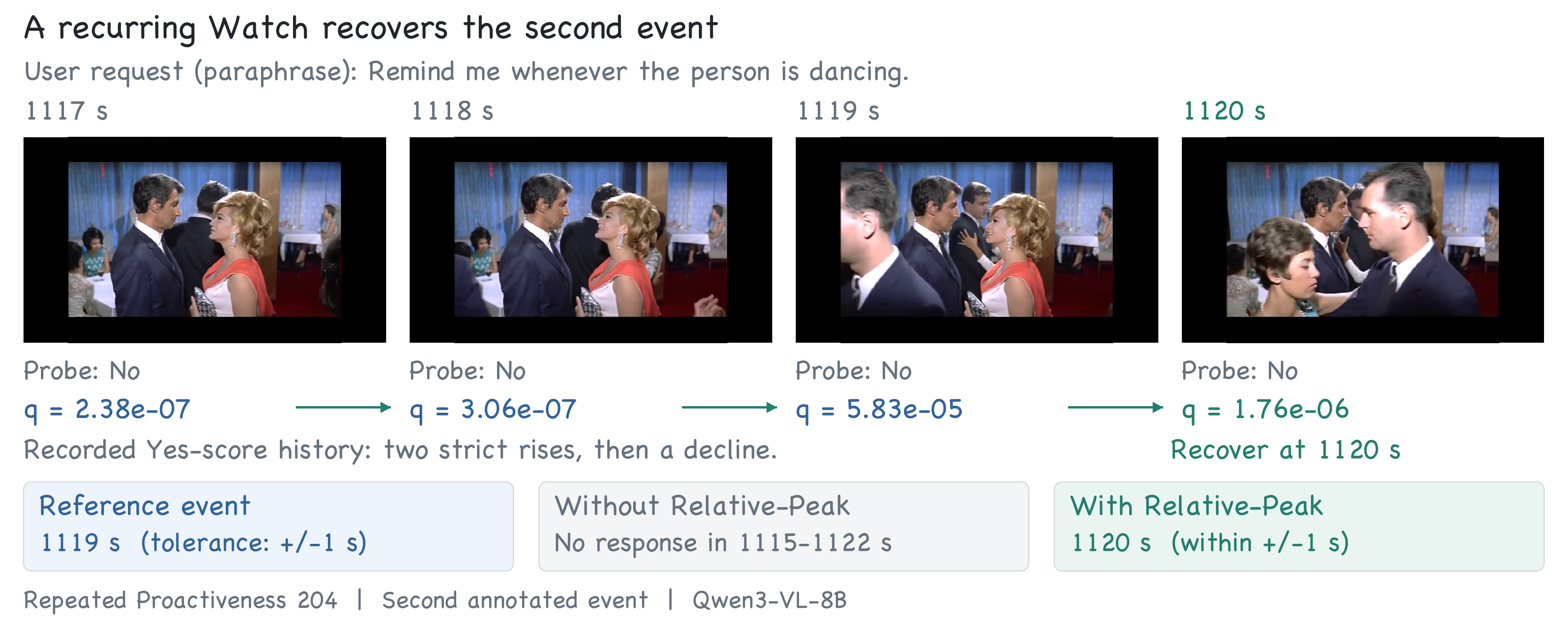}
\caption{\wwrevision{\textbf{Recovering a later occurrence under a recurring request.}
Repeated Proactiveness~204 asks for reminders whenever the person is
dancing. The displayed sequence covers the second annotated event
(1119\,s). Full responds at 1120\,s after the score declines; OFF produces
no response in this event's 1115--1122\,s evaluation window.}}
\label{fig:peak_demo_dance}
\end{figure}

\begin{figure}[!htbp]
\centering
\includegraphics[width=\linewidth]{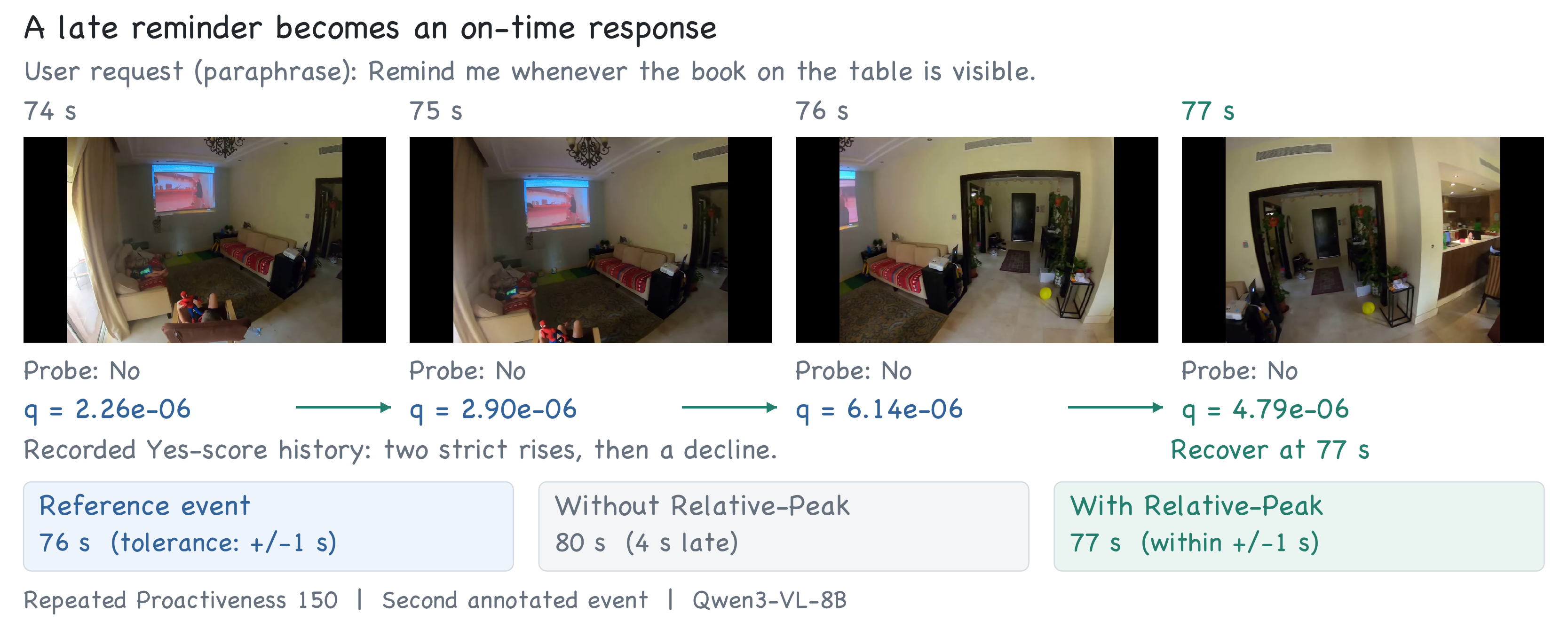}
\caption{\wwrevision{\textbf{Recovering an on-time response from a late-notification case.}
Repeated Proactiveness~150 monitors a book on the table. For the second
annotated event at 76\,s, OFF responds at 80\,s, outside the $\pm1$\,s
tolerance. Full confirms the decline after the 76\,s score peak and
responds at 77\,s. This is a timing recovery rather than a completely
missing OFF response.}}
\label{fig:peak_demo_book}
\end{figure}

\wwrevision{Missed reminders observed during practical use motivated the recovery
branch. \mbox{Figures~\ref{fig:peak_demo_sign}--\ref{fig:peak_demo_book}}
illustrate this behavior on three IPIBench episodes with Qwen3-VL-8B.
Each shows original sampled frames and the recorded normalized Yes score
$q$ from the current-frame crop-mosaic probe
(\mbox{Appendix~\ref{app:relative_peak}}). Although all four binary outputs remain
``No'', two score rises followed by a decline produce a recovery
candidate. The response is released at the confirmation frame, without
backdating it to the peak. Full and OFF are the independent runs of the
full-collection ablation in \mbox{Table~\ref{tab:relative_peak_ablation}}; these
selected examples illustrate recovered event timing.}

\FloatBarrier
\end{document}

%% file: authors.tex
\author{%
Chao Yuan\textsuperscript{1,*}, Hewen Pan\textsuperscript{1,2,*},
Jiyang Qi\textsuperscript{1}, Daoxin Zhang\textsuperscript{1}, Cheng Chen\textsuperscript{1}\\[4pt]
\normalfont\textsuperscript{1}Xiaohongshu Inc.
\normalfont\textsuperscript{2}Huazhong University of Science and Technology \\[2pt]
\normalfont\textsuperscript{*}Equal contribution.}
\hypersetup{pdfauthor={Chao Yuan, Hewen Pan, Jiyang Qi, Daoxin Zhang, Cheng Chen}}

%% file: method_relative_peak_rule.tex
\begin{equation}
\begin{aligned}
\kappa_{i,n}={}&[\hat y_{i,n-3:n}=\mathrm{No}^{4}]
 \land[\xi_{i,n-3}<\xi_{i,n-2}<\xi_{i,n-1}]\\
 &\land[\xi_{i,n}<\xi_{i,n-1}]
 \land\left[\xi_{i,n-1}>
 \max_{\substack{j\in H_{i,n}\\j\le n-2}}\xi_{i,j}\right].
\end{aligned}
\label{eq:relative_peak}
\end{equation}